\documentclass[9pt,a4paper,twocolumn]{article}

\usepackage[top=2.0cm,bottom=2.0cm,left=1.7cm,right=1.7cm,
            columnsep=0.6cm]{geometry}
\usepackage[fontsize=9.5pt]{fontsize}

\usepackage[utf8]{inputenc}
\usepackage[T1]{fontenc}
\usepackage[english]{babel}
\usepackage{times}
\usepackage{microtype}
\usepackage{marvosym}   % \Letter envelope glyph for the corresponding author
\usepackage{xcolor}

\usepackage{amsmath,amsfonts,amssymb,bm}
\usepackage{dsfont}
\usepackage{nicefrac}
\usepackage[version=3]{mhchem}

\newcommand{\rr}{\mathbb{R}}

\usepackage{booktabs}
\usepackage{multirow}
\usepackage{graphicx}
\usepackage{pdfpages}
\usepackage[labelfont=bf,font=small,justification=justified,
            singlelinecheck=false]{caption}
\DeclareCaptionLabelSeparator{bar}{ \textbar\ }
\usepackage{subcaption}

\usepackage{titlesec}
\titleformat{\section}{\normalfont\bfseries\large}{\thesection}{1em}{}
\titleformat{\subsection}{\normalfont\bfseries\normalsize}{\thesubsection}{1em}{}
\titleformat{\subsubsection}{\normalfont\bfseries\itshape\normalsize}{\thesubsubsection}{1em}{}

\usepackage[super,comma,sort&compress]{natbib}
\usepackage{url}
\usepackage{hyperref}
\hypersetup{colorlinks=true,allcolors=blue}
\usepackage{doi}

\usepackage{setspace}
\usepackage[mathlines]{lineno}
\newcommand*\patchAmsMathEnvironmentForLineno[1]{%
  \expandafter\let\csname old#1\expandafter\endcsname\csname #1\endcsname
  \expandafter\let\csname oldend#1\expandafter\endcsname\csname end#1\endcsname
  \renewenvironment{#1}%
    {\linenomath\csname old#1\endcsname}%
    {\csname oldend#1\endcsname\endlinenomath}}%
\newcommand*\patchBothAmsMathEnvironmentsForLineno[1]{%
  \patchAmsMathEnvironmentForLineno{#1}%
  \patchAmsMathEnvironmentForLineno{#1*}}%
\AtBeginDocument{%
  \patchBothAmsMathEnvironmentsForLineno{equation}%
  \patchBothAmsMathEnvironmentsForLineno{align}%
  \patchBothAmsMathEnvironmentsForLineno{gather}%
  \patchBothAmsMathEnvironmentsForLineno{multline}%
  \patchBothAmsMathEnvironmentsForLineno{flalign}%
  \patchBothAmsMathEnvironmentsForLineno{alignat}%
}

\usepackage{fancyhdr}
\fancypagestyle{titlepage}{%
  \fancyhf{}%
  \fancyfoot[C]{\footnotesize\thepage}}

\newcommand{\blfootnote}[1]{%
  \begingroup
  \renewcommand{\thefootnote}{}\footnotetext{#1}%
  \addtocounter{footnote}{-1}%
  \endgroup}

\begin{document}

%% ---- full-width title block and abstract --------------------------------
\twocolumn[{%
\thispagestyle{titlepage}
\begin{center}
\vspace{-0.4cm}
{\raggedright\bfseries\fontsize{19}{23}\selectfont
 SQUID: Structure- and Quantum-field-informed Inverse Molecular Designer\par}

\vspace{0.45cm}

{\raggedright\fontsize{11}{13}\selectfont
 Florian B. Hinz\textsuperscript{1},
 Ziyu She\textsuperscript{2} \&
 Giuseppe M. J. Barca\textsuperscript{1,3\,\Letter}\par}
\end{center}

\vspace{0.35cm}

{\fontsize{9.8}{12.4}\selectfont
Molecular recognition is governed by electrostatics, yet deep generative
models of 3D molecular structure rarely exploit them. Here we
present SQUID, a generative model of protein-bound ligands conditioned on
quantum-mechanical electrostatic potential (ESP) fields computed at the
GFN2-xTB level on surface point clouds. SQUID uses
three ESP channels: ligand, pocket, and the interaction residual from their
combination. Each can be supplied or withheld, letting one model perform ligand-
and structure-based scaffold hopping and \emph{de novo} design. We train
atomistic (SQUID-A) and fragment-wise (SQUID-F) variants on GEOM-drugs
and CrossDocked2020. Generating 100 molecules across 81 held-out binding sites, SQUID-A recovers the reference interaction field while changing the scaffold in $30.8\%$ of valid
generations, at $87.7\%$ of sites. Recovery does not require chemical similarity to the reference: fingerprint similarity explains under $10\%$ of the
variance in field similarity, making the field a complementary axis for
generation. Conditioning on the pocket field also
improves \emph{de novo} validity.
\par}

\vspace{0.5cm}
\hrule
\vspace{0.55cm}
}]

\blfootnote{%
\footnotesize
\textsuperscript{1}Monash Institute of Pharmaceutical Sciences, Monash
University, Parkville, VIC 3052, Australia.
\textsuperscript{2}Department of Pharmaceutical Sciences, University of Basel,
Klingelbergstrasse 50, 4056 Basel, Switzerland.
\textsuperscript{3}School of Computing, Australian National University,
Canberra, ACT 2600, Australia.
\textsuperscript{\Letter}email: \texttt{giuseppe.barca@monash.edu}}

\section{Introduction}
The discovery of new molecules holds great promises for medicine and material design and is consequently an active field of research. Specifically since the rise of machine learning the domain has seen an abundance of approaches targeting different aspects of molecular generation \cite{survey_zhang,texas_sharpshooter}.

Broadly, molecular generation can be distinguished into ligand-based approaches and structure-based approaches. While ligand-based models condition on ligand-only features, e.g. for similarity search or property optimization, structure-based molecular generation conditions on a protein pocket and aims to directly generate a suitable binder.

Autoregressive models \cite{autofragdiff,flag,Zhang_2024,pocket2mol} build up molecules iteratively, one atom or one fragment at a time, by sampling from the joint distribution via its factorization into conditional distributions. While this approach has several advantages such as the natural usage of fragments as building blocks and the coupling with synthesizability constraints \cite{shen2025compositional}, it poses its own challenges such as the choice of the starting point in 3D space and the stopping criterion for the iterative building. On the other hand, the models currently leading for structure-based design, generate molecule components jointly, relying on equivariant diffusion or flow matching \cite{guan2023d,pilot,Hu_2025,molcraft,drugflow,flowmol3,Schneuing_2024}. 

While small molecule 3D data is available in great number \cite{zinc20,geom,pubchem3d} \cite{omol25}, high quality data of protein-ligand complexes is rare, imposing an obstacle for machine learning. Several approaches have been taken taken to mitigate this problem, such as the generation of simulated data \cite{misato} and synthetic protein-ligand data \cite{sair,bindingnet} or pretraining structure-based models on abundant small molecule data or other biomolecules \cite{anewOmni}

Another approach for overcoming data scarcity and improving model generalizability, but also for steering towards a desired chemical subspace, is the incorporation of inductive biases and context information reflecting varying degrees of physical realism. Besides making models SE(3)-equivariant, generating fragments instead of single atoms, or aligning the model with specific target properties \cite{drugflow}, the conditioning on features such as pharmacophore points \cite{pharmadiff}, interaction patterns, shape \cite{Chen_2025} or electron densities \cite{ECloudGen,Liu_2026,Li_2025} has been a promising direction.

Molecular recognition is governed by the field a molecule projects into its
environment rather than by its bond graph. Two molecules with little
fingerprint overlap and no common scaffold can present closely similar
electrostatics to a binding site, which is what makes bioisosteric replacement
possible and what makes it largely invisible to the two-dimensional descriptors
that dominate virtual screening. Electrostatics therefore define a complementary axis
of molecular similarity, one that fingerprint- and scaffold-based measures
span only partially. A generative model given the field as context should be able to move
along the chemical axis while holding the electrostatic one approximately
fixed, which is the scaffold-hopping problem stated exactly. The pocket and
interaction electrostatics channels introduced in this work extend this beyond the ligand: the
interaction residual describes the field the ligand and pocket
produce together, and cannot be expressed by any ligand-only method.

While large-scale calculations of electrostatic potentials (ESP) at the accuracy level of DFT or higher are currently computationally prohibitive for big systems, semi-empirical quantum approximations offer a reasonable compromise between accuracy and computational cost. Noticeably, ShEPhERD-2 \cite{sheperd2} (and earlier ShEPhERD \cite{sheperd}) was introducing ESP points at the level of GFN2-xTB for ligand-based molecular generation with applications in bioisosteric fragment merging, dual-target design, selectivity engineering, and modality hopping.

In this work we present SQUID (\textit{S}tructure- and \textit{QU}antum-field-informed \textit{I}nverse molecular \textit{D}esigner), a molecular generation model conditioned on electrostatic potential fields of multiple channels (ligand, protein, and interaction) at the level of GNF2-xTB, solving ligand-based and structure-based scaffold hopping, as well as de novo design, in a unified approach. By pretraining on small molecule data (GEOM-drugs \cite{geom}) and fine-tuning on protein-ligand complex data (Crossdocked2020 \cite{crossdocked}), annotated with semiempirical electrostatic potential fields evaluated on surface point clouds, we demonstrate that our model can generate novel, chemically valid molecules while preserving the electrostatic profile of a given reference ligand, individually as well as in the interaction with the pocket. 
Furthermore, we show that de novo design can also be improved by conditioning on the electrostatic profile of the pocket.

We build our model based on the recently published state-of-the-art fully-atomistic model FlOWR.ROOT \cite{flowr_root}. As a comparison and fragment-wise reference baseline, we similarly build a second ESP-conditioned model based on the state-of-the-art fragment-wise model AnewOmni \cite{anewOmni}. We refer to our fully atomistic model as SQUID-A, while the fragment-wise model will be termed SQUID-F throughout the manuscript.

\begin{figure*}[p]
	\centering
	\includegraphics[width=\textwidth,height=0.88\textheight,keepaspectratio]{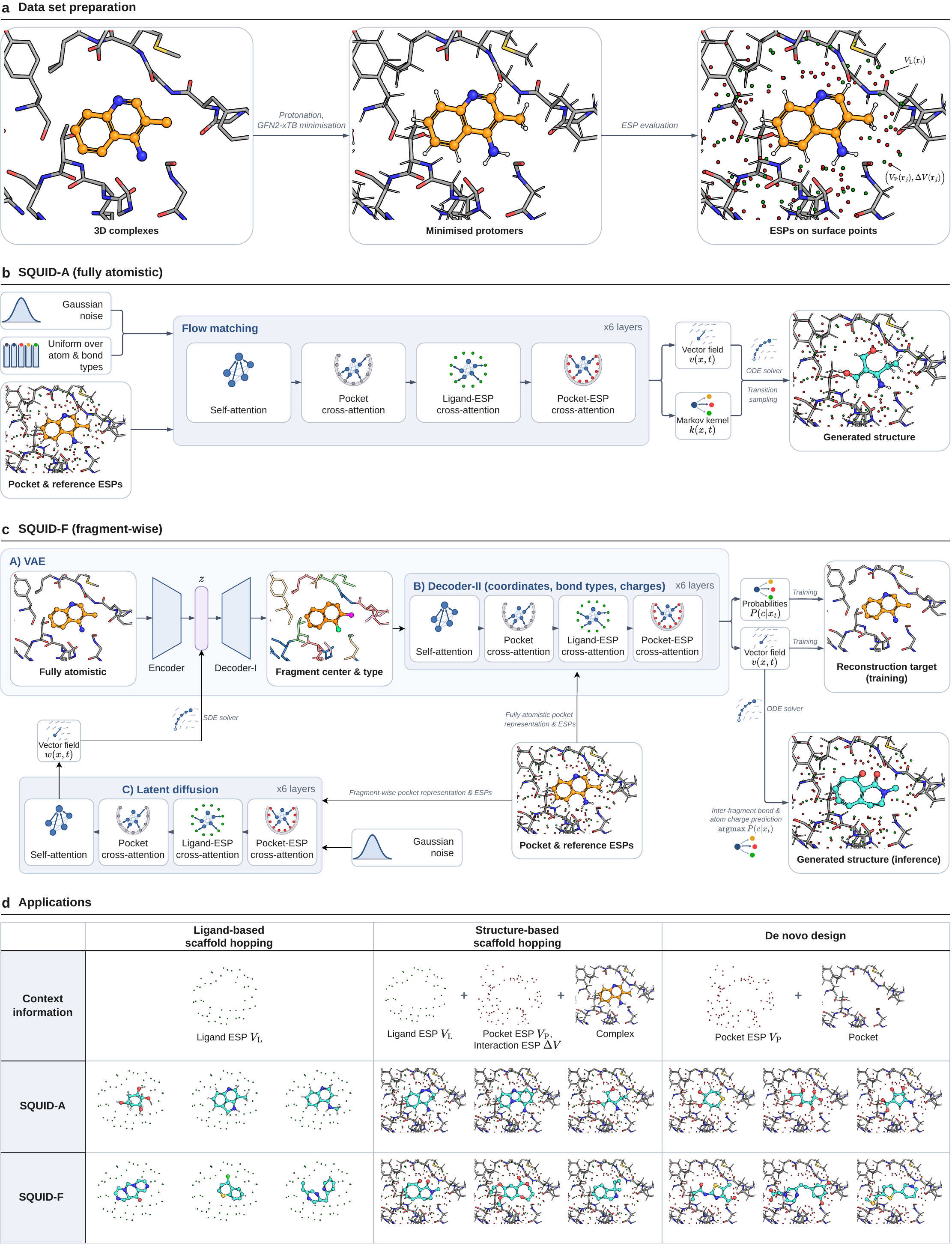}
	\caption{Overview of the data set preparation (a), SQUID-A (b), SQUID-F (c), and applications (d).}
	\label{fig:overview}
\end{figure*}

\section{Results}
Both SQUID models were evaluated on the held-out CrossDocked2020 test set consisting of 81 diversely chosen binding sites. Per binding site, one hundred molecules were generated by each model SQUID-A and SQUID-F.
Four conditioning regimes were compared:
(i) \emph{structure-based scaffold hopping}, conditioned on the pocket, pocket ESP, the interaction ESP and the
reference ligand's ESP; (ii) \emph{ligand-based scaffold
	hopping}, conditioned on the reference ligand's ESP alone, with no pocket
information; (iii) \emph{de novo generation}, conditioned only on the pocket and pocket ESP; and (iv) the \emph{de novo generation baseline}, conditioned only on the pocket without electrostatic conditioning. A visual illustration of conditioning regimes (i)-(iii) is given in Figure \ref{fig:overview} d. Successful structure-based scaffold hopping generations by SQUID-A and SQUID-F for diverse test set pockets are displayed in Figure \ref{fig:hopping-examples}.

In Section \ref{sec:validity_sub} we report validity and uniqueness results for SQUID-A and SQUID-F in the regimes (i)-(iv). In Section~\ref{sec:decoupling} we investigate for structure-based scaffold hopping the probabilistic relationship between the chemical similarity and ESP similarity of the generations to the reference structure, finding that ESP recovery does not require chemical relatedness. We provide a more detailed analysis on the ligand-based and structure-based scaffold hopping success in terms of the recovery of the ligand's ESP in Section~\ref{sec:liggrid}, the interaction ESP in Section~\ref{sec:esp_sub} and jointly in Section~\ref{sec:overlap}.

Since SQUID-F predicts hydrogens implicitly via formal charges, they were added to its generated molecules through pocket-aware restrained minimisation, with all pocket atoms and ligand heavy atoms held fixed. 

\subsection{Validity and uniqueness}
\label{sec:validity_sub}
Generated molecules were first screened using PoseBusters~\cite{posebusters}. 
We denote by PB$_{\mathrm{mol}}$ the rate of molecules satisfying all ligand-only PoseBusters checks, while PB reports the rate of molecules passing all PoseBusters checks, including the geometric relationship between protein and ligand. This distinction is particularly important because ligand-based scaffold hopping does not receive pocket information and therefore cannot explicitly account for the placement of its generated molecules within the target pocket. 
Furthermore, the valid molecules were deduplicated \emph{within each binding site} based on canonical SMILES. Accordingly, we denote by  uPB$_{\mathrm{mol}}$ and uPB the proportion of unique PB$_{\mathrm{mol}}$-valid and unique PB-valid molecules, respectively.
In Table~\ref{tab:validity} we report the results for ligand- and structure-based scaffold hopping, while Table~\ref{tab:validity_dn} displays the results for de novo design comparing pocket ESP conditioning with the pocket-only conditioned baseline.

\begin{table}[t]
	\centering
	\caption{Validity and uniqueness of generations in ligand-based and structure-based scaffold hopping.
		\textbf{PB$_{\mathrm{mol}}$}: fraction of generated molecules passing
		all ligand-only PoseBusters checks.
		\textbf{uPB$_{\mathrm{mol}}$}: fraction of generated molecules passing
		all ligand-only PoseBusters checks and are unique within their respective binding
		sites.
		\textbf{PB}: fraction of generated molecules passing all PoseBusters
		checks.
		\textbf{uPB}: fraction of generated molecules that are both
		PoseBusters-valid and unique within their respective binding sites.
		All rates are calculated over the 8100 generated samples per regime
		(81 binding sites $\times$ 100 samples).}
	\label{tab:validity}
	\scriptsize
	\setlength{\tabcolsep}{2pt}
	\begin{tabular*}{\columnwidth}{@{\extracolsep{\fill}}llcccc@{}}
		\toprule
		Regime & Model & PB$_{\mathrm{mol}}$ & uPB$_{\mathrm{mol}}$ & PB & uPB\\
		\midrule
		\multirow{2}{2.2cm}{Structure-based scaffold hopping}
		& SQUID-A & \textbf{62.7\%} & \textbf{55.7\%} & \textbf{58.0\%} & \textbf{51.4\%} \\
		& SQUID-F & 31.4\% & 31.1\% & 31.4\% & 31.1\% \\
		\addlinespace
		\multirow{2}{2.2cm}{Ligand-based scaffold hopping}
		& SQUID-A & \textbf{59.3\%} & \textbf{55.8\%} & \textbf{24.7\%} & \textbf{21.7\%} \\
		& SQUID-F & 54.1\% & 54.0\% & 12.5\% & 12.5\% \\
		\bottomrule
	\end{tabular*}
\end{table}

\begin{table}[t]
	\centering
	\caption{Validity and uniqueness of \emph{de novo} generations conditioned on pocket with pocket ESP vs the pocket-only conditioned baseline. Metrics are defined as in Table~\ref{tab:validity}, and all
		rates are likewise calculated over the 8100 generated samples per
		regime (81 binding sites $\times$ 100 samples).}
	\label{tab:validity_dn}
	\scriptsize
	\setlength{\tabcolsep}{2pt}
	\begin{tabular*}{\columnwidth}{@{\extracolsep{\fill}}llcccc@{}}
		\toprule
		Regime & Model & PB$_{\mathrm{mol}}$ & uPB$_{\mathrm{mol}}$ & PB & uPB\\
		\midrule
		\multirow{2}{2.2cm}{De novo with ESP}
		& SQUID-A & \textbf{67.1\%} & \textbf{66.6\%} & \textbf{60.6\%} & \textbf{60.1\%} \\
		& SQUID-F & 49.7\% & 49.5\% & 49.6\% & 49.5\% \\
		\addlinespace
		\multirow{2}{2.2cm}{De novo without ESP}
		& SQUID-A & \textbf{63.9\%} & \textbf{63.2\%} & \textbf{55.6\%} & \textbf{55.0\%} \\
		& SQUID-F & 37.6\% & 37.0\% & 37.5\% & 36.9\% \\
		\bottomrule
	\end{tabular*}
\end{table}

We firstly observe that over all four metrics and in all four regimes, the fully atomistic model SQUID-A scores higher than the fragment-wise model SQUID-F.

Naturally, both models show a sharp decline when comparing PB vs PB$_{\mathrm{mol}}$ for ligand-based scaffold hopping, since there is no pocket-awareness in the ligand generation, the only spatial information being provided by the reference binder's ESP. Interestingly, while SQUID-A shows similar PB$_{\mathrm{mol}}$ values for ligand-based and structure-based scaffold hopping (59.3 \% vs 62.7 \%), the fragment-wise model SQUID-F seems to have a harder time to generate realistic ligands given the pocket vs molecules in isolation (54.1 \% vs 31.4 \%). Obviously SQUID-F struggles more to reconcile physical realism of a generation with the additional constraint of matching a specific pocket. In terms of uniqueness, we observe that almost all PB-valid molecules of SQUID-F are different, while for SQUID-A 11.4\% of the structure-based and 11.9 \% of the ligand-based scaffold hopping generations are copies. In total, SQUID-A ends up with 51.4\% of uPB-valid molecules, while SQUID-F produces 31.1 \% such molecules. 

For de novo design, we note that both models significantly benefit from the additional pocket ESP context information compared to the pocket-only baseline: The rate of uPB-valid molecules increases by 5.1 percentage points for SQUID-A and by 12.6 percentage points for SQUID-F. For both models almost all generations are unique. 

We observe that overall, both models show higher performance for de novo design than for structure-based scaffold hopping. It seems plausible that reproducing the conditional distribution of molecules matching a specific reference binder's ESP is more challenging than reproducing the marginal distribution of arbitrary binding molecules. We note that this effect is substantially more pronounced for SQUID-F, with a decrease of 18.4 percentage points in uPB relative to pocket-conditioned de novo generation, compared with 8.7 percentage points for SQUID-A.

Finally, we observe that for all pocket-conditioned regimes, the difference between PB and PB$_{\mathrm{mol}}$ is more pronounced for SQUID-A than SQUID-F, indicating that in these regimes SQUID-F mostly fails intramolecular validity checks.

For structure-based scaffold hopping, the generations of SQUID-F predominantly fail the checks of bond-lengths (52.3\%) and bond-angles (53.8\%), compared to 2.3\% and 2.9\% for SQUID-A. However, SQUID-F performs better on molecular connectivity and protein--ligand compatibility, with disconnected structures occurring in 5.4\% of generated molecules, compared to 16.7\% for SQUID-A, and protein--ligand clashes in 1.1\% compared with 8.6\%.

For ligand-based scaffold hopping, SQUID-F's failure rates on bond-length and bond-angle drop to 19.4\% and 23.4\%, respectively. However, the minimum-distance-to-protein check fails for 80.7\% of generated molecules, compared with 1.1\% in the structure-based regime; volume overlap with the protein also increases from 0.9\% to 21.4\%. SQUID-A exhibits the same pattern, although to a lesser extent, with failure rates of 63.4\% and 10.8\% for these two protein-proximity checks, compared with 8.6\% and 0.0\% in the structure-based regime.

\subsection{Electrostatic similarity is only weakly predicted by chemical
similarity}
\label{sec:decoupling}
Scaffold hopping aims to reproduce a reference ligand's electrostatic properties by a different chemical structure. We investigate how strongly the electrostatic similarity requirement constrains the generation to structural similarity. For that purpose, we analyze the joint distribution of ESP similarity and chemical similarity for generations by SQUID. The analysis in this section is restricted to uPB-valid generations (see Table~\ref{tab:validity}) in the structure-based scaffold hopping regime (compare Fig.~\ref{fig:overview}).

We evaluate electrostatic similarity based on the ligand ESP $V_{\mathrm{L}}$, evaluated at the surface points of the reference ligand, and the interaction ESP evaluated at the pocket surface points of the reference complex. The electrostatic similarity between the generated molecule and the reference molecule is quantified by the Tanimoto coefficient.
The Tanimoto coefficient $T_{V_{\mathrm{L}}}$ denotes the similarity between reference and generation along the ligand ESP channel $V_{\mathrm{L}}$, while $T_{\Delta V}$ denotes the Tanimoto coefficient for the interaction ESP channel. Likewise, the chemical similarity is quantified by the Tanimoto coefficient $T_{\mathrm{ECFP4}}$ between the Morgan fingerprints (radius 2, ECFP4) of a generated molecule and its reference.

\begin{figure*}[t]
	\centering
	\includegraphics[width=\textwidth]{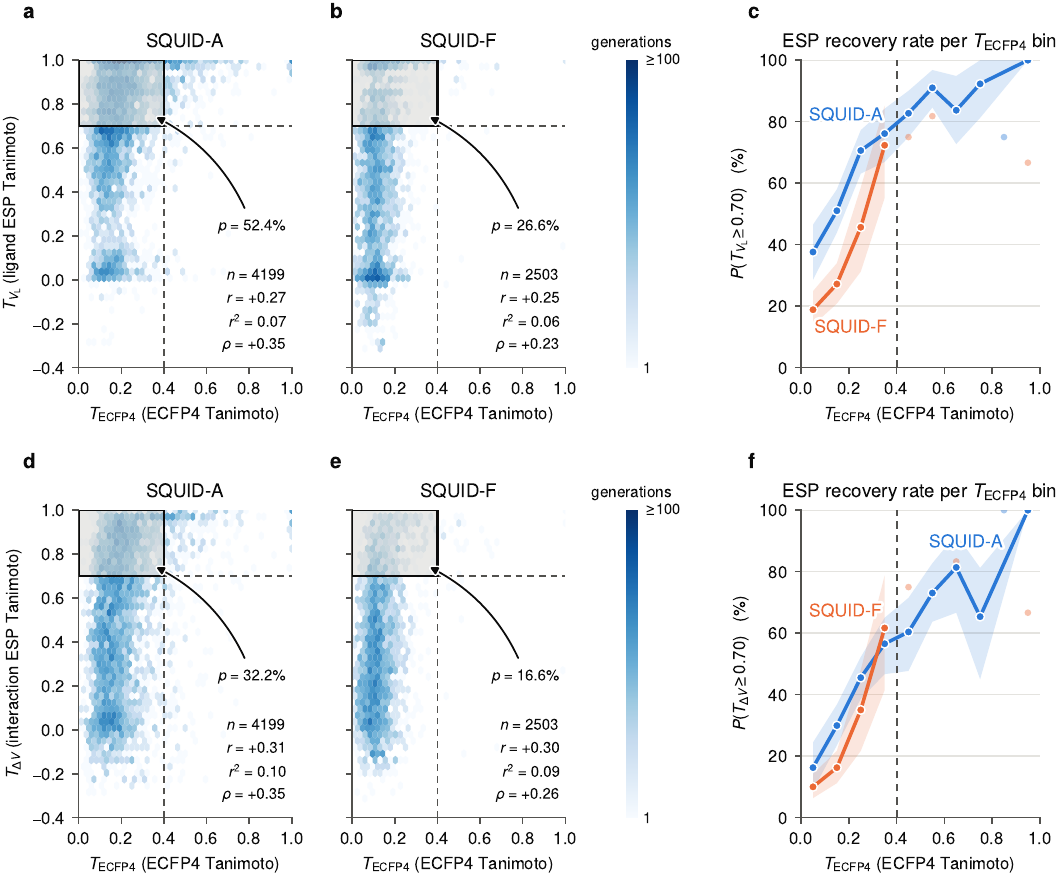}
  \caption{\textbf{Electrostatic similarity is only weakly predicted by
        chemical similarity.}
        For each of the 81 test-set binding sites, 100 molecules were
        generated. The horizontal axis shows $T_{\mathrm{ECFP4}}$ throughout;
        the vertical axis shows $T_{V_{\mathrm{L}}}$ in
        \textbf{a}--\textbf{c} and $T_{\Delta V}$ in
        \textbf{d}--\textbf{f}. {\boldmath$n$}: number of uPB-valid
        generations.
        \textbf{Hexbin panels} (\textbf{a}, \textbf{b}, \textbf{d},
        \textbf{e}): each cell shows the number of generations falling
        within it, on a logarithmic colour scale shared across all four
        panels.
        \textbf{Shaded rectangle}: molecules satisfying both criteria in
        Section~\ref{sec:decoupling}: $T_{\mathrm{ECFP4}} \leq 0.40$ and
        $T_{V_{\mathrm{L}}} \geq 0.70$ in \textbf{a}, \textbf{b}; $T_{\mathrm{ECFP4}} \leq 0.40$ and $T_{\Delta V} \geq 0.70$ in \textbf{d},\textbf{e}.
        {\boldmath$p$}: fraction of molecules in each panel satisfying
        both criteria.
        \textbf{Dashed lines}: the thresholds for electrostatic and
        chemical similarity.
        {\boldmath$r$} and {\boldmath$\rho$}: Pearson and Spearman
        correlations, respectively, between the two continuous Tanimoto
        similarity measures; {\boldmath$r^2$}: proportion of the variance
        in electrostatic similarity accounted for by chemical similarity.
        \textbf{Binned panels} (\textbf{c}, \textbf{f}): molecules are
        grouped into bins of width $0.10$ in $T_{\mathrm{ECFP4}}$; each
        marker shows the fraction satisfying the electrostatic criterion in
        that bin.
        \textbf{Faint markers}: bins containing fewer than
        $15$ molecules, which are excluded from the line and shaded band.
        \textbf{Shaded band}: 95\% confidence interval from 2000 bootstrap
        resamples clustered by the 81 binding sites.
        }
	\label{fig:decoupling}
\end{figure*}

We visualize the joint distribution of $T_{V_{\mathrm{L}}}$ and $T_{\mathrm{ECFP4}}$ for SQUID-A and SQUID-F in Figure~\ref{fig:decoupling}~a,b, while Figure~\ref{fig:decoupling}~d,e shows the joint distribution of $T_{\Delta V}$ and $T_{\mathrm{ECFP4}}$ for both models. 

Firstly, we observe that the vast majority of generations of SQUID-A and SQUID-F is chemically different from its reference. More specifically, 91.3\% of generations of SQUID-A and 98.8\% of genenerations of SQUID-B have a chemical similarity $T_{\mathrm{ECFP4}}\leq 0.4$, meaning their chemical structure is mostly unrelated to their reference. The median  $T_{\mathrm{ECFP4}}$ is 0.18 for SQUID-A and 0.12 for SQUID-F, showing that in general neither of the models is reproducing the reference bond graph.

Nevertheless, ESP similarity along both channels $V_{\mathrm{L}}$ and $\Delta V$ is positively, though weakly, correlated with chemical similarity: For $V_{\mathrm{L}}$, we obtain a Pearson correlation of 0.27 for SQUID-A and 0.25 for SQUID-F. Similarly, we obtain for $\Delta V$ a correlation of 0.31 for SQUID-A and 0.30. Table~\ref{tab:decoupling_vl} shows that ligand ESP recovery is more frequent among chemically similar generations: $86.6\%$ of SQUID-A's generations with $T_{\mathrm{ECFP4}} > 0.40$ recover $V_{\mathrm{L}}$, against $57.4\%$ of those with $T_{\mathrm{ECFP4}} \leq 0.40$. The odds ratio of $0.21$ ($0.11$ for SQUID-F) summarises this difference. For the interaction ESP channel $\Delta V$ we observe a similar pattern with an OR of 0.24 for SQUID-A and 0.07 for SQUID-F (see Table \ref{tab:decoupling_dv}). Figure~\ref{fig:decoupling}~c,f resolves the same relationship without imposing a threshold on chemical similarity, showing that the likelihood of ESP recovery increases with chemical similarity to the reference.

\begin{figure}[t]
	\centering
	\includegraphics[width=\columnwidth]{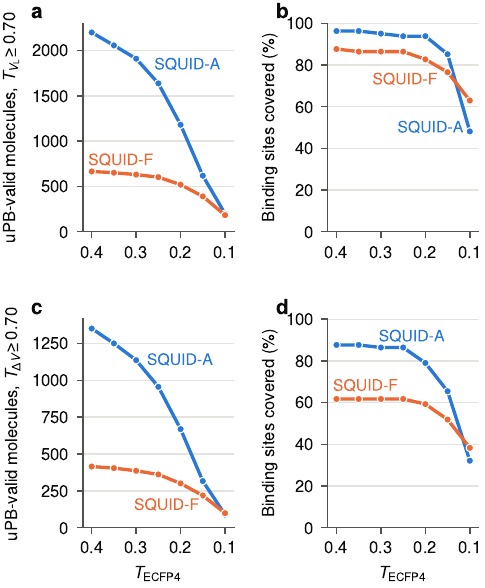}
	\caption{\textbf{Scaffold hopping persists under increasingly stringent chemical similarity thresholds.}
\textbf{a}, Number of unique molecules recovering the ligand ESP ($T_{V_{\mathrm{L}}} \geq 0.70$).
\textbf{b}, Number of binding sites covered by these molecules.
\textbf{c}, \textbf{d}, As in \textbf{a} and \textbf{b}, respectively, but for the interaction ESP ($T_{\Delta V} \geq 0.70$).
All results are based on the same uPB-valid structure-based generations. The horizontal axis shows the threshold $\kappa$ applied to $T_{\mathrm{ECFP4}}$. At each value of $\kappa$, molecules satisfying $T_{\mathrm{ECFP4}} \leq \kappa$ are counted, with the threshold tightened from $0.40$ (the criterion used in Table~\ref{tab:decoupling}) to $0.10$.}
	\label{fig:sweep}
\end{figure}

While it does not surprise that such a relationship exists (e.g. specific local ESP patterns constrain to a small set of functional groups), the key insight and substantive result is that the relationship is loose enough such that the ESP field similarity is largely an independent axis of molecular similarity. For the generations under both SQUID models, chemical similarity accounts for less than 7\% of the variance in ligand ESP similarity and less than 10\% of the variance of the interaction ESP similarity. Crucially, the vast majority of generations that express a similar ESP are chemically different from the reference: $84.2\%$ of the generations of SQUID-A ($94.7\%$ for SQUID-F) with $T_{\Delta V}\geq 0.7$ satisfy $T_{\mathrm{ECFP4}}\leq 0.4$, and for $T_{V_{\mathrm{L}}}\geq 0.7$ the corresponding fractions are $87.4\%$ and $96.5\%$. We note that the yield and binding site coverage of such generations still remains substantial under far more restrictive chemical diversity thresholds (see Figs.~\ref{fig:sweep}), and the pattern is not dependent on the particular threshold  choices on chemical and electrostatic similarity (see Supplementary Figs.~\ref{fig:threshgrid_vl} and~\ref{fig:threshgrid_dv}). Indeed, even restricting to $T_{\mathrm{ECFP4}}\leq 0.2$, we still obtain for SQUID-A 1180 unique PoseBusters-valid molecules satisfying $T_{V_{\mathrm{L}}}\geq 0.70$, distributed across 76 out of 81 binding sites. Similarly, SQUID-A generates 669 uPB-valid molecules across 64 binding sites satisfying $T_{\Delta V}\geq 0.70$.

We conclude that ESP recovery does not require chemical relatedness, and that ESP similarity places only a weak constraint on chemical diversity. Conditioning on the ESP therefore accesses a dimension of molecular similarity that fingerprints and scaffolds span only partially — precisely the dimension along which scaffold hopping operates.

\begin{table*}[t]
	\centering
\caption{\textbf{Chemical similarity raises the likelihood of ESP recovery, but recovery rarely requires it.}
	$\boldsymbol{n}$: number of uPB-valid generations.
	$\boldsymbol{P(A)\cdot P(B)}$: expected fraction under the assumption of independence of the electrostatic recovery and chemical dissimilarity criteria; $\boldsymbol{P(A\cap B)}$: fraction satisfying both criteria.
	$\boldsymbol{OR}$: odds ratio for the two criteria co-occurring, with 95\% confidence intervals from 2,000 bootstrap resamples clustered by the 81 binding sites.  
	$\boldsymbol{P(B\mid A)}$: fraction of ESP-recovering generations that are chemically dissimilar.}
	\label{tab:decoupling}

	\begin{subtable}{\textwidth}
		\centering
		\subcaption{Ligand ESP $V_{\mathrm{L}}$, over the uPB-valid generations.
			$A=\{T_{V_{\mathrm{L}}} \geq 0.70\}$, the set of electrostatically similar generations; $B=\{T_{\mathrm{ECFP4}} \leq 0.40\}$, the set of chemically dissimilar generations.}
		\label{tab:decoupling_vl}
		\scriptsize
		\setlength{\tabcolsep}{4pt}
		\begin{tabular*}{\textwidth}{@{\extracolsep{\fill}}lcccccccccc@{}}
			\toprule
			Model & $n$ & $P(A)$ & $P(B)$ & $P(B \mid A)$ & $P(B \mid A^{c})$ & $P(A \mid B)$ & $P(A \mid B^{c})$ & $P(A)\cdot P(B)$ & $P(A \cap B)$ & OR [95\% CI] \\
			\midrule
			SQUID-A & 4199 & 59.9\% & 91.3\% & 87.4\% & 97.1\% & 57.4\% & 86.6\% & 54.7\% & 52.4\% & 0.21 [0.12, 0.31] \\
			SQUID-F & 2503 & 27.5\% & 98.8\% & 96.5\% & 99.6\% & 26.9\% & 77.4\% & 27.2\% & 26.6\% & 0.11 [0.04, 0.28] \\
			\bottomrule
		\end{tabular*}
	\end{subtable}

	\vspace{7pt}

	\begin{subtable}{\textwidth}
		\centering
		\subcaption{Interaction ESP $\Delta V$, over the uPB-valid generations.
			$A=\{T_{\Delta V} \geq 0.70\}$, the set of electrostatically similar generations; $B=\{T_{\mathrm{ECFP4}} \leq 0.40\}$, the set of chemically dissimilar generations.}
		\label{tab:decoupling_dv}
		\scriptsize
		\setlength{\tabcolsep}{4pt}
		\begin{tabular*}{\textwidth}{@{\extracolsep{\fill}}lcccccccccc@{}}
			\toprule
			Model & $n$ & $P(A)$ & $P(B)$ & $P(B \mid A)$ & $P(B \mid A^{c})$ & $P(A \mid B)$ & $P(A \mid B^{c})$ & $P(A)\cdot P(B)$ & $P(A \cap B)$ & OR [95\% CI] \\
			\midrule
			SQUID-A & 4199 & 38.2\% & 91.3\% & 84.2\% & 95.7\% & 35.3\% & 69.6\% & 34.9\% & 32.2\% & 0.24 [0.16, 0.35] \\
			SQUID-F & 2503 & 17.5\% & 98.8\% & 94.7\% & 99.6\% & 16.8\% & 74.2\% & 17.3\% & 16.6\% & 0.07 [0.03, 0.15] \\
			\bottomrule
		\end{tabular*}
	\end{subtable}
\end{table*}

\subsection{Ligand ESP recovery}
\label{sec:liggrid}

In Section~\ref{sec:decoupling}, we show that electrostatic similarity is only weakly predicted by chemical similarity. We now quantify the recovery of the reference ligand's own electrostatic potential $V_{\mathrm{L}}$ across the ligand- and structure-based scaffold hopping generations, considering both the frequency of successful recovery and its distribution across binding sites.

We classify uPB-valid generations as ligand ESP hits (Hit$_{V_{\mathrm{L}}}$) when they satisfy $T_{V_{\mathrm{L}}} \geq 0.70$ and
$T_{\mathrm{ECFP4}} \leq 0.40$. We additionally report Hit$_{V_{\mathrm{L}}}^{\mathrm{BM}}$, which requires a different Bemis--Murcko scaffold from the reference ligand. Table~\ref{tab:liggrid} reports the corresponding hit rates.

Hit rates alone do not reveal how successful generation is distributed across binding sites. We therefore additionally report the fraction of binding sites for which at least one generated molecule satisfies the Hit$_{V_\mathrm{L}}^{\mathrm{BM}}$ criteria (see \textit{Site Coverage} in Table \ref{tab:liggrid}).

We observe that for structure-based scaffold hopping, the proportion of hits amongst uPB-valid generations Hit$_{V_{\mathrm{L}}}^{\mathrm{BM}}$ is about twice as high for SQUID-A compared to SQUID-F (50.4 \% vs 24.2\%). While SQUID-A does not show a significant difference in the Hit$_{V_{\mathrm{L}}}^{\mathrm{BM}}$ rate between structure-based and ligand-based generation, the co-adaptation to the pocket information as well as to the reference ligand ESP reduced the Hit$_{V_{\mathrm{L}}}^{\mathrm{BM}}$ rate of SQUID-F from 35.4 \% to 24.2 \%.

Site coverage is high under structure-based conditioning for both models, but markedly lower under ligand-based conditioning. Under structure-based conditioning, SQUID-A produces at least one molecule satisfying the Hit$_{V_{\mathrm{L}}}^{\mathrm{BM}}$ criteria at 78 of the 81 test sites (96.3\%), while SQUID-F does so at 71 (87.7\%). Under ligand-based conditioning, recovery is achieved at 63 (77.8\%) for SQUID-A and 46 (56.8\%) for SQUID-F. Averaged across all 81 binding sites, SQUID-A produces 26.1 molecules satisfying the Hit$_{V_{\mathrm{L}}}^{\mathrm{BM}}$ criteria per site under structure-based conditioning and 11.9 under ligand-based conditioning, compared with 7.5 and 4.4 for SQUID-F, respectively.

\begin{table}[t]
	\centering
	\caption{
		Recovery of the reference ligand's own electrostatic potential  $V_{\mathrm{L}}$ under a chemical-diversity constraint.
		\textbf{Hit$_{V_{\mathrm{L}}}$}: fraction amongst uPB-valid molecules that satisfy $T_{V_{\mathrm{L}}} \geq 0.70$ and
        $T_{\mathrm{ECFP4}} \leq 0.40$.
		\textbf{Hit$_{V_{\mathrm{L}}}^{\mathrm{BM}}$}: fraction amongst uPB-valid molecules that satisfy both Hit$_{V_{\mathrm{L}}}$ criteria and have in addition a Bemis--Murcko scaffold different from that of the reference ligand.
		\textbf{Site Coverage}: fraction of binding sites with at least one molecule satisfying the Hit$_{V_{\mathrm{L}}}^{\mathrm{BM}}$ criteria.}
	\label{tab:liggrid}
	\scriptsize
	\setlength{\tabcolsep}{2pt}
	\begin{tabular*}{\columnwidth}{@{\extracolsep{\fill}}llccc@{}}
		\toprule
		Regime & Model & Hit$_{V_{\mathrm{L}}}$  & Hit$_{V_{\mathrm{L}}}^{\mathrm{BM}}$  & Site Coverage  \\
		\midrule
		\multirow{2}{2.2cm}{Structure-based scaffold hopping}
		& SQUID-A & \textbf{52.4\%} & \textbf{50.4\%} & \textbf{96.3\%} \\
		& SQUID-F & 26.6\% & 24.2\% & 87.7\% \\
		\addlinespace
		\multirow{2}{2.2cm}{Ligand-based scaffold hopping}
		& SQUID-A & \textbf{56.4\%} & \textbf{54.2\%} & \textbf{77.8\%} \\
		& SQUID-F & 36.3\% & 35.4\% & 56.8\% \\
		\bottomrule
	\end{tabular*}
\end{table}

\begin{figure*}[t]
	\centering
	\begin{minipage}[t]{0.49\textwidth}\centering
		\includegraphics[width=\textwidth]{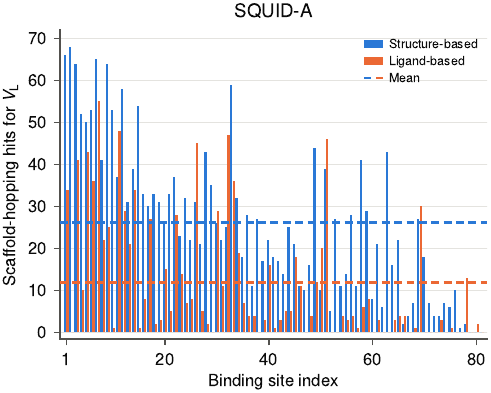}
	\end{minipage}\hfill
	\begin{minipage}[t]{0.49\textwidth}\centering
		\includegraphics[width=\textwidth]{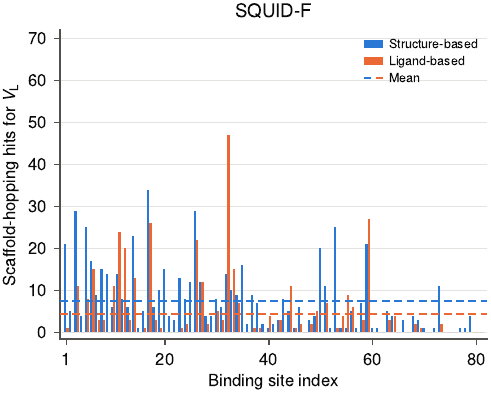}
	\end{minipage}
	\caption{Per-site hits according to Hit$_{V_{\mathrm{L}}}^{\mathrm{BM}}$ for SQUID-A and SQUID-F across the 81 binding sites of the test set, with 100 molecules generated at each site. The horizontal axis represents the binding sites, the vertical axis shows the number of uPB-valid molecules recovering the reference ligand's ESP $V_{\mathrm{L}}$, under chemical dissimilarity constraints (ECFP4 fingerprint and Bemis--Murcko scaffold). Dashed lines indicate the mean across all 81 sites for each regime, in the corresponding regime colour.}
	\label{fig:sitehits_vl}
\end{figure*}

We refer to Figure~\ref{fig:sitehits_vl} for a more detailed, site-level view of number of hits (in terms of Hit$_{V_{\mathrm{L}}}^{\mathrm{BM}}$) across the 81 test pockets. Note that since one hundred molecules were generated for every site, hit counts are directly comparable across sites. The binding site indexing is consistent across Figures~\ref{fig:sitehits_vl}--\ref{fig:overlap_lig}.

\subsection{Interaction ESP recovery}
\label{sec:esp_sub}

Analogously to Section~\ref{sec:liggrid}, we want to investigate how many generations in both scaffold-hopping regimes reproduce the interaction ESP $\Delta V$.
% For uPB-valid generations, we calculate $\Delta V$ at the same pocket surface points as the given reference.

Analogously to Section~\ref{sec:liggrid}, we define Hit$_{\Delta V}$ as the fraction amongst uPB-valid molecules that satisfy  $T_{\Delta V} \geq 0.70$ and $T_{\mathrm{ECFP4}} \leq 0.40$. The Hit$_{\Delta V}^{\mathrm{BM}}$ rate in addition filters out similar Bemis-Murcko scaffolds compared to the reference. The results are provided in table \ref{tab:esp}.

We observe that for structure-based scaffold hopping, the proportion of hits amongst uPB-valid generations Hit$_{\Delta V}^{\mathrm{BM}}$ is about twice as high for SQUID-A compared to SQUID-F (30.8 \% vs 14.7\%).

\begin{figure*}[t]
	\centering
	% <<CHANGED: site_hitrate_A/F were the old mol-gate figures.
	\begin{minipage}[t]{0.49\textwidth}\centering
		\includegraphics[width=\textwidth]{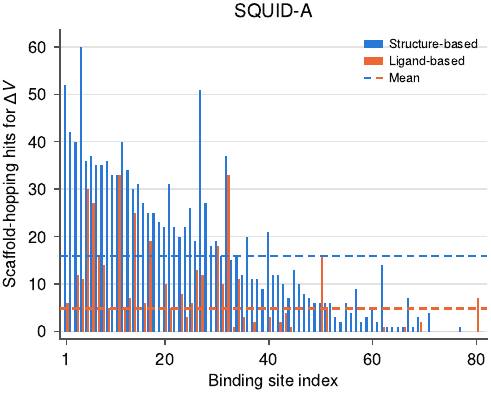}
	\end{minipage}\hfill
	\begin{minipage}[t]{0.49\textwidth}\centering
		\includegraphics[width=\textwidth]{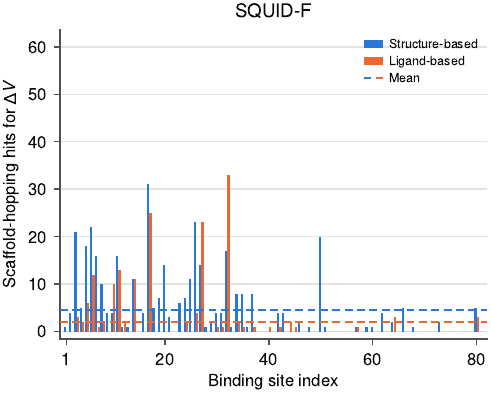}
	\end{minipage}
	\caption{Per-site hits according to Hit$_{\Delta V}^{\mathrm{BM}}$ for SQUID-A and SQUID-F across the 81 binding sites of
		the test set, with 100 molecules generated at each site. The horizontal axis represents the binding sites, the vertical axis shows the number of uPB-valid molecules recovering the reference interaction ESP $\Delta V$, under chemical dissimilarity constraints (ECFP4 fingerprint and Bemis--Murcko scaffold). Dashed lines indicate the mean across all 81 sites for each regime, in the corresponding regime colour.}
	\label{fig:sitehits}
\end{figure*}

For SQUID-A, the  Hit$_{\Delta V}^{\mathrm{BM}}$ rate is significantly lower for ligand-based scaffold hopping than structure-based scaffold hopping (22.2\% vs 30.8\%). Note that we define Hit$_{\Delta V}^{\mathrm{BM}}$ as the proportion of hits \textit{within} the set of uPB-valid generations. Therefore, the seemingly lower Hit$_{\Delta V}^{\mathrm{BM}}$ rate for SQUID-F in structure-based compared to ligand-based scaffold hopping still corresponds to a substantially higher absolute number of hits within generations (see uPB in Table \ref{tab:validity}). This also becomes evident by comparing the binding site coverage (last column of Table \ref{tab:esp}), which is almost twice as high for structure-based scaffold hopping  (87.7\% for SQUID-A and 61.7\% for SQUID-F) compared to ligand-based scaffold hopping (46.9\% for SQUID-A and 33.3\% for SQUID-F). Similar as before a binding site level view of hits (in terms of Hit$_{\Delta V}^{\mathrm{BM}}$) is provided in Figure~\ref{fig:sitehits}.

\begin{table}[t]
	\centering
	\caption{Recovery of electrostatic interaction potential under chemical-diversity filter.
		\textbf{Hit$_{\Delta V}$}: fraction amongst uPB-valid molecules that satisfy $T_{\Delta V} \geq 0.70$ and $T_{\mathrm{ECFP4}} \leq 0.40$.
	\textbf{Hit$_{\Delta V}^{\mathrm{BM}}$}: fraction amongst  uPB-valid molecules that satisfy both Hit$_{\Delta V}$ criteria and have in addition a Bemis--Murcko scaffold different from that of the reference ligand.
	\textbf{Site Coverage}: fraction of binding sites with at least one molecule satisfying the Hit$_{\Delta V}^{\mathrm{BM}}$ criteria.}
	\label{tab:esp}
	\scriptsize
	\setlength{\tabcolsep}{2pt}
	\begin{tabular*}{\columnwidth}{@{\extracolsep{\fill}}llccc@{}}
		\toprule
		Regime & Model & Hit$_{\Delta V}$  & Hit$_{\Delta V}^{\mathrm{BM}}$  & Site Coverage  \\
		\midrule
		\multirow{2}{2.2cm}{Structure-based scaffold hopping}
		& SQUID-A & \textbf{32.2\%} & \textbf{30.8\%} & \textbf{87.7\%} \\
		& SQUID-F & 16.6\% & 14.7\% & 61.7\% \\
		\addlinespace
		\multirow{2}{2.2cm}{Ligand-based scaffold hopping}
		& SQUID-A & \textbf{23.8\%} & \textbf{22.2\%} & \textbf{46.9\%} \\
		& SQUID-F & 17.3\% & 16.5\% & 33.3\% \\
		\bottomrule
	\end{tabular*}
\end{table}

Averaged across all 81 sites, SQUID-A produces 16.0 molecules satisfying the Hit$_{\Delta V}^{\mathrm{BM}}$ criteria per site under structure-based conditioning and 4.9 under ligand-based conditioning, compared with 4.5 and 2.1 for SQUID-F.

\subsection{Joint ESP recovery $V_{\mathrm{L}}$ and $\Delta V$}
\label{sec:overlap}

In the following we investigate the relationship between Hit$_{V_{\mathrm{L}}}^{\mathrm{BM}}$ and Hit$_{\Delta V}^{\mathrm{BM}}$ over uPB-valid molecules.

Firstly, we notice that amongst uPB-valid molecules, the Pearson correlation between  $T_{V_{\mathrm{L}}}$ and $T_{\Delta V}$ is moderately high with 0.48 (structure-based) and 0.46 (ligand-based) for SQUID-A, and 0.54 (structure-based) and 0.50 (ligand-based) for SQUID-F.

\begin{figure*}[t]
	\centering
	\begin{minipage}[t]{0.49\textwidth}\centering
		\includegraphics[width=\textwidth]{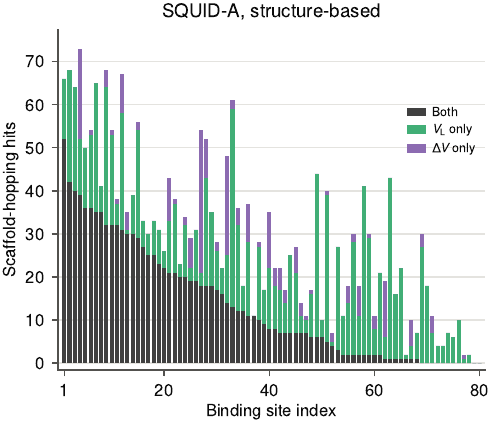}
	\end{minipage}\hfill
	\begin{minipage}[t]{0.49\textwidth}\centering
		\includegraphics[width=\textwidth]{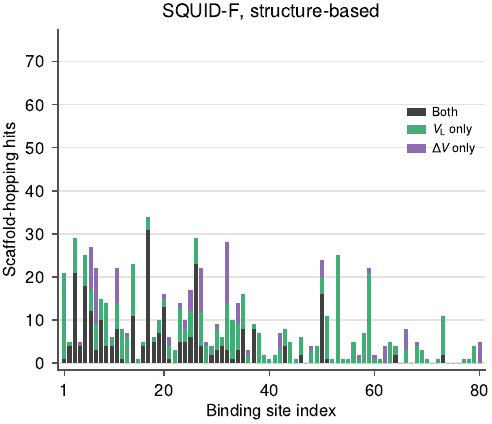}
	\end{minipage}
        \caption{Per-site hits of structure-based scaffold hopping according to Hit$_{V_{\mathrm{L}}}^{\mathrm{BM}}$ and Hit$_{\Delta V}^{\mathrm{BM}}$ for SQUID-A and SQUID-F, both evaluated over the uPB-valid set. For each of the 81 test set binding sites, 100 molecules were generated. Joint hits are shown in black, $V_{\mathrm{L}}$-only hits in green and $\Delta V$-only hits in purple. }
	\label{fig:overlap_struct}
	\label{fig:overlap_a_struct}
\end{figure*}

\begin{figure*}[t]
	\centering
	\begin{minipage}[t]{0.49\textwidth}\centering
		\includegraphics[width=\textwidth]{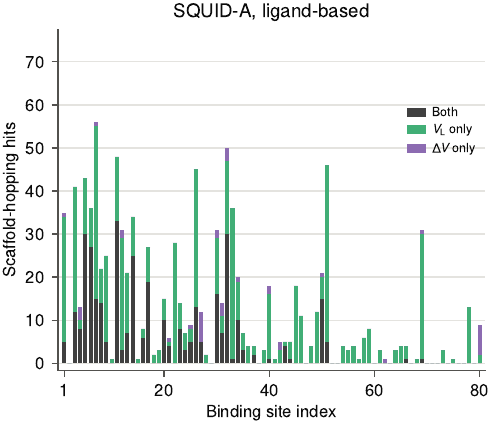}
	\end{minipage}\hfill
	\begin{minipage}[t]{0.49\textwidth}\centering
		\includegraphics[width=\textwidth]{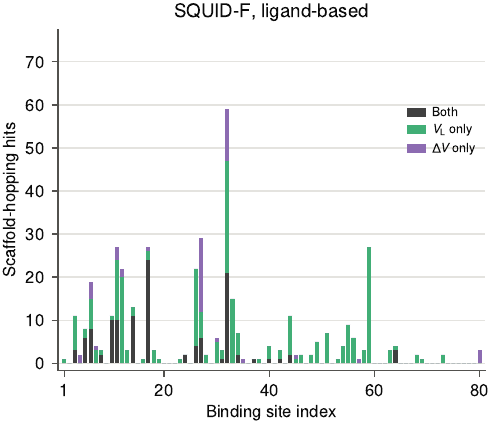}
	\end{minipage}
	\caption{Per-site hits of ligand-based scaffold hopping for SQUID-A and SQUID-F, same representation as in Figure~\ref{fig:overlap_struct}.}
	\label{fig:overlap_lig}
	\label{fig:overlap_f_lig}
\end{figure*}

In Figures \ref{fig:overlap_a_struct} and \ref{fig:overlap_f_lig}, the
number of hits in the sense of Hit$_{V_{\mathrm{L}}}^{\mathrm{BM}}$ and Hit$_{\Delta V}^{\mathrm{BM}}$ are shown per binding site for structure-based generations and ligand-based generations respectively. The number of generations satisfying only the filter of Hit$_{V_{\mathrm{L}}}^{\mathrm{BM}}$ is shown in green, those only satisfying  Hit$_{\Delta V}^{\mathrm{BM}}$ in purple and those satisfying both in black.

We observe that there is overall a much larger number of generations satisfying Hit$_{V_{\mathrm{L}}}^{\mathrm{BM}}$ than Hit$_{\Delta V}^{\mathrm{BM}}$. In fact, for structure-based generation, 82.3\% of generations of SQUID-A (71.9\% for SQUID-F) satisfying Hit$_{\Delta V}^{\mathrm{BM}}$ also satisfy Hit$_{V_{\mathrm{L}}}^{\mathrm{BM}}$, while the reverse is only true for 50.2\% (43.6\% for SQUID-F). Since ligand-based generation was only conditioned on $V_{\mathrm{L}}$, it does not surprise that the same pattern is more pronounced in this case, with 90.1\% of SQUID-A generations (70.7\% for SQUID-F) satisfying Hit$_{\Delta V}^{\mathrm{BM}}$ also satisfy Hit$_{V_{\mathrm{L}}}^{\mathrm{BM}}$, while the reverse is true for 36.9\% (33.0\% for SQUID-F).

While even for structure-based generation the pretraining on ligand-only data has contributed to this pattern, it seems plausible that matching the reference ligand's electrostatic profile $V_{\mathrm{L}}$ is to a large extent a necessary but insufficient condition to match the reference's interaction electrostatic profile $\Delta V$, since the former is driven by the ligand alone while the latter is dependent on both the ligand and pocket.

We note that structure-based SQUID-A generates at least one sample satisfying both criteria in 68 of the 81 test sites, while structure-based SQUID-F achieves a coverage for both criteria in 38 out of 81 pockets. For ligand-based generations the corresponding numbers are 35 for SQUID-A and 19 for SQUID-F.

\subsection{Ablation study}

We investigate the effect of ligand-based pretraining on the fragment-wise model SQUID-F, by comparing against a baseline trained from scratch only on the protein-ligand complex set using random weight initialisation. All other configurations are kept identical.

We report the results for the pretrained model vs the complex-only trained model in Table
Tables~\ref{tab:frag_ablation_validity} to \ref{tab:frag_ablation_esp}. All rates are calculated over the same 81 test binding sites, using the metric definitions introduced in Tables~\ref{tab:validity}--\ref{tab:esp}.

\begin{table}[t]
	\centering
	\caption{SQUID-F: ligand-based pretrained model vs training
		from scratch. All rates are
		calculated over the same 81 test binding sites (100 samples per site) using
		the metric definitions introduced in Tables~\ref{tab:validity}--\ref{tab:esp}.}
	\label{tab:frag_ablation}
	\scriptsize
	\setlength{\tabcolsep}{2pt}
	
	\begin{subtable}{\columnwidth}
		\centering
		\caption{Validity and uniqueness, structure-based scaffold hopping.}
		\label{tab:frag_ablation_validity}
		\begin{tabular*}{\columnwidth}{@{\extracolsep{\fill}}lcccc@{}}
			\toprule
			Init. & PB$_{\mathrm{mol}}$ & uPB$_{\mathrm{mol}}$ & PB & uPB\\
			\midrule
			Pretrained & \textbf{31.4\%} & \textbf{31.1\%} & \textbf{31.4\%} & \textbf{31.1\%} \\
			Scratch    & 21.3\% & 21.2\% & 21.3\% & 21.2\% \\
			\bottomrule
		\end{tabular*}
	\end{subtable}
	
	\vspace{1.5ex}
	
	\begin{subtable}{\columnwidth}
		\centering
		\caption{Validity and uniqueness, \emph{de novo} generation with ESP.}
		\label{tab:frag_ablation_validity_dn}
		\begin{tabular*}{\columnwidth}{@{\extracolsep{\fill}}lcccc@{}}
			\toprule
			Init. & PB$_{\mathrm{mol}}$ & uPB$_{\mathrm{mol}}$ & PB & uPB\\
			\midrule
			Pretrained & \textbf{49.7\%} & \textbf{49.5\%} & \textbf{49.6\%} & \textbf{49.5\%} \\
			Scratch    & 32.6\% & 32.5\% & 32.5\% & 32.5\% \\
			\bottomrule
		\end{tabular*}
	\end{subtable}
	
	\vspace{1.5ex}
	
	\begin{subtable}{\columnwidth}
		\centering
		\caption{Recovery of $V_{\mathrm{L}}$, structure-based scaffold hopping.}
		\label{tab:frag_ablation_liggrid}
		\begin{tabular*}{\columnwidth}{@{\extracolsep{\fill}}lccc@{}}
			\toprule
			Init. & Hit$_{V_{\mathrm{L}}}$ & Hit$_{V_{\mathrm{L}}}^{\mathrm{BM}}$ & Site Coverage \\
			\midrule
			Pretrained & \textbf{26.6\%} & \textbf{24.2\%} & \textbf{87.7\%} \\
			Scratch    & 14.5\% & 14.0\% & 61.7\% \\
			\bottomrule
		\end{tabular*}
	\end{subtable}
	
	\vspace{1.5ex}
	
	\begin{subtable}{\columnwidth}
		\centering
		\caption{Recovery of $\Delta V$, structure-based scaffold hopping.}
		\label{tab:frag_ablation_esp}
		\begin{tabular*}{\columnwidth}{@{\extracolsep{\fill}}lccc@{}}
			\toprule
			Init. & Hit$_{\Delta V}$ & Hit$_{\Delta V}^{\mathrm{BM}}$ & Site Coverage \\
			\midrule
			Pretrained & \textbf{16.6\%} & \textbf{14.7\%} & \textbf{61.7\%} \\
			Scratch    & 8.6\% & 8.3\% & 40.7\% \\
			\bottomrule
		\end{tabular*}
	\end{subtable}
\end{table}

Ligand-based pretraining improves validity in both structure-based scaffold hopping (Table~\ref{tab:frag_ablation_validity}) and de novo design (Table~\ref{tab:frag_ablation_validity_dn}). The rate of unique PoseBusters-valid molecules increases by 9.9 percent points for structure-based scaffold hopping, from 21.2\% to 31.1\%, and by 17.0 percent points for de novo generation, from 32.5\% to 49.5\%.

For structure-based scaffold hopping, pretraining also improves the recovery of both electrostatic potentials (Tables~\ref{tab:frag_ablation_liggrid} and~\ref{tab:frag_ablation_esp}). Hit$_{V_{\mathrm{L}}}^{\mathrm{BM}}$ increases from 14.0\% to 24.2\% and Hit$_{\Delta V}^{\mathrm{BM}}$ from 8.3\% to 14.7\%, while site coverage increases from 61.7\% to 87.7\% and from 40.7\% to 61.7\%, respectively. 

We conclude that pretraining on small-molecule data transfers to the protein--ligand complex setting, benefiting both the geometric validity of generated molecules, as well as the recovery of the reference electrostatic profiles under the chemical-diversity constraints.

\section{Discussion}

We introduce \textit{SQUID} (\textit{S}tructure- and \textit{QU}antum-informed
\textit{I}nverse molecular \textit{D}esigner), showing that electrostatic
potential (ESP) fields at the level of GFN2-xTB provide a valuable physical
inductive bias for scaffold hopping and de novo design.

The central finding is that SQUID generates molecules which hold the
reference's electrostatic profile while leaving its chemistry behind, and that
these two properties are largely independent of one another: fingerprint
similarity accounts for under $10\%$ of the variance in field similarity, and
the large majority of field-recovering generations are chemically distinct from
the reference. Conditioning on the field therefore gives access to a complementary
dimension of molecular similarity, one that fingerprints and scaffolds span
only partially and that is precisely the dimension scaffold hopping requires. The interaction channel
extends this beyond the ligand to the field that ligand and pocket produce
together, a quantity no ligand-only method can express.

SQUID was instantiated as a fully-atomistic model SQUID-A and a fragment-wise model SQUID-F.
The incorporation of multiple channels of ESP signal $(V_{\mathrm{L}}, \Delta V, V_{\mathrm{P}})$ allows SQUID to unify ligand-based scaffold hopping, structure-based scaffold hopping and de novo design.

Both models were pretrained on GEOM-drugs and fine-tuned on CrossDocked2020 and evaluated on 81 test set complexes. 

We demonstrate the capability of scaffold hopping in terms of PoseBusters-validity and the recovery of the reference ESPs $V_{\mathrm{L}}$ and $\Delta V$ under chemical diversity filters. For de novo design, we show that the PoseBusters-validity of generations under SQUID-A and SQUID-F increases when additionally conditioning on the pocket ESP compared to pocket-only conditioning.

Several limitations bound these conclusions. Validity and field recovery are
geometric and electrostatic read-outs: they do not establish binding, and no
docking, free-energy or experimental validation is reported here. The
contribution of each ESP channel is not separated for structure-based scaffold hopping, so the information signal cannot yet be clearly attributed to the ligand, pocket or interaction field individually. The comparison between SQUID-A and SQUID-F confounds the fragment-wise
representation with differences in backbone, parameter count, training budget
and hydrogen treatment. Results come from single training runs on one dataset
split, without seed replicates. Per-channel ablations, a comparison against
electrostatics derived from classical point charges, and scaling to larger
models and datasets are in preparation.

Beyond the ablations and scaling noted above, the natural next steps are
\emph{in silico} validation by molecular dynamics and free-energy calculation,
and ultimately \emph{in vitro} testing of selected designs.

\section{Methods}

\subsection{Dataset preparation}
SQUID was pretrained on GEOM-drugs~\cite{geom}, a collection of drug-like molecules with energy-annotated conformers, and fine-tuned on protein--ligand complexes derived from CrossDocked2020~\cite{crossdocked}. While no filtering was necessary on the GEOM-drugs small molecule data set, the complex data set was undergoing several filtering steps.

Starting from version 1.3 of CrossDocked2020, we firstly applied selection criteria similar to those of Luo et al.\cite{luo2021generative} and Masuda et al.\cite{masuda}, retaining only cross-docked complexes whose binding pose deviates by less than 1.0~\AA{} RMSD from the crystallographic reference. Poses were screened further by ligand--protein distance to remove steric clashes as well as ligands that are not in contact with the pocket. Receptors for which a second ligand of the original PDB entry lies within 8~\AA{} of the binding site were discarded, since in this case the cross-docking did not account for the presence of the second ligand and may therefore result in unrealistic binding events. Ligands were additionally restricted to 10--50 heavy atoms and to the elements C, N, O, S, F, Cl, Br, P, I, B, Si, Se, and Bi. Furthermore, we dropped metaloproteins from the data set, as it is not trivial to decide whether the metal ions were observed as crystallization artifacts or as part of the binding mechanism.

Protonation states were assigned to the complex data using the Schr\"odinger Protein Preparation Wizard together with Epik at pH~7.4, keeping up to five states within an energy penalty window of 1.5~kcal/mol of the lowest-energy state. Ligands that were fragmented or failed rdkit sanitization checks after protonation were discarded. Ligand geometries in the pocket were subsequently relaxed with GFN2-xTB using ALPB implicit water solvation. For the small molecules of GEOM-drugs we assigned the top ranked protonation states via Epik pH~7.4, minimized under similar parameters with GFN2-xTB. 

Following established practice for CrossDocked-based generative models~\cite{luo2021generative,pocket2mol}, the dataset was split by binding pocket, holding out 81 pockets for evaluation, so that no test pocket is seen during training.

\subsection{Surface point construction}
\label{sec:surface_points}
\begin{figure}[htbp]
	\centering
	\includegraphics[width=0.9\linewidth]{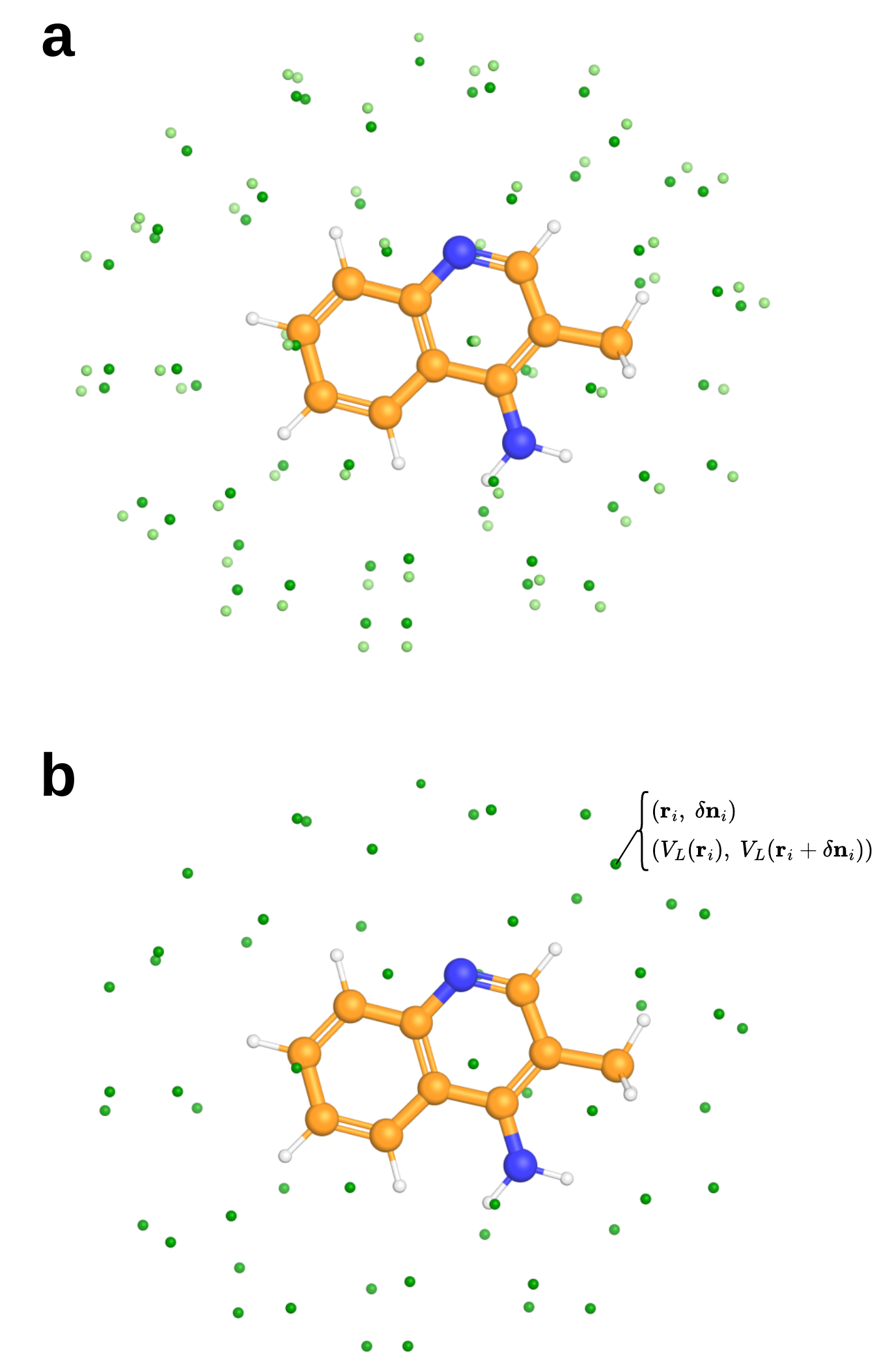}
	\caption{\textbf{a}: The reference ligand together with its two-shell ESP surface points (first shell: dark green; second shell: light green). \textbf{b}: Each ESP node carries equivariant features ($\mathbf{r}_i$, $\delta\,\mathbf{n}_i$) and invariant features ($V_{\mathrm{L}}(\mathbf{r}_i)$, $V_{\mathrm{L}}(\mathbf{r}_i+\delta\,\mathbf{n}_i)$).}
	\label{fig:ligand_esp}
\end{figure}

\begin{figure}[htbp]
	\centering
	\includegraphics[width=1.0\linewidth]{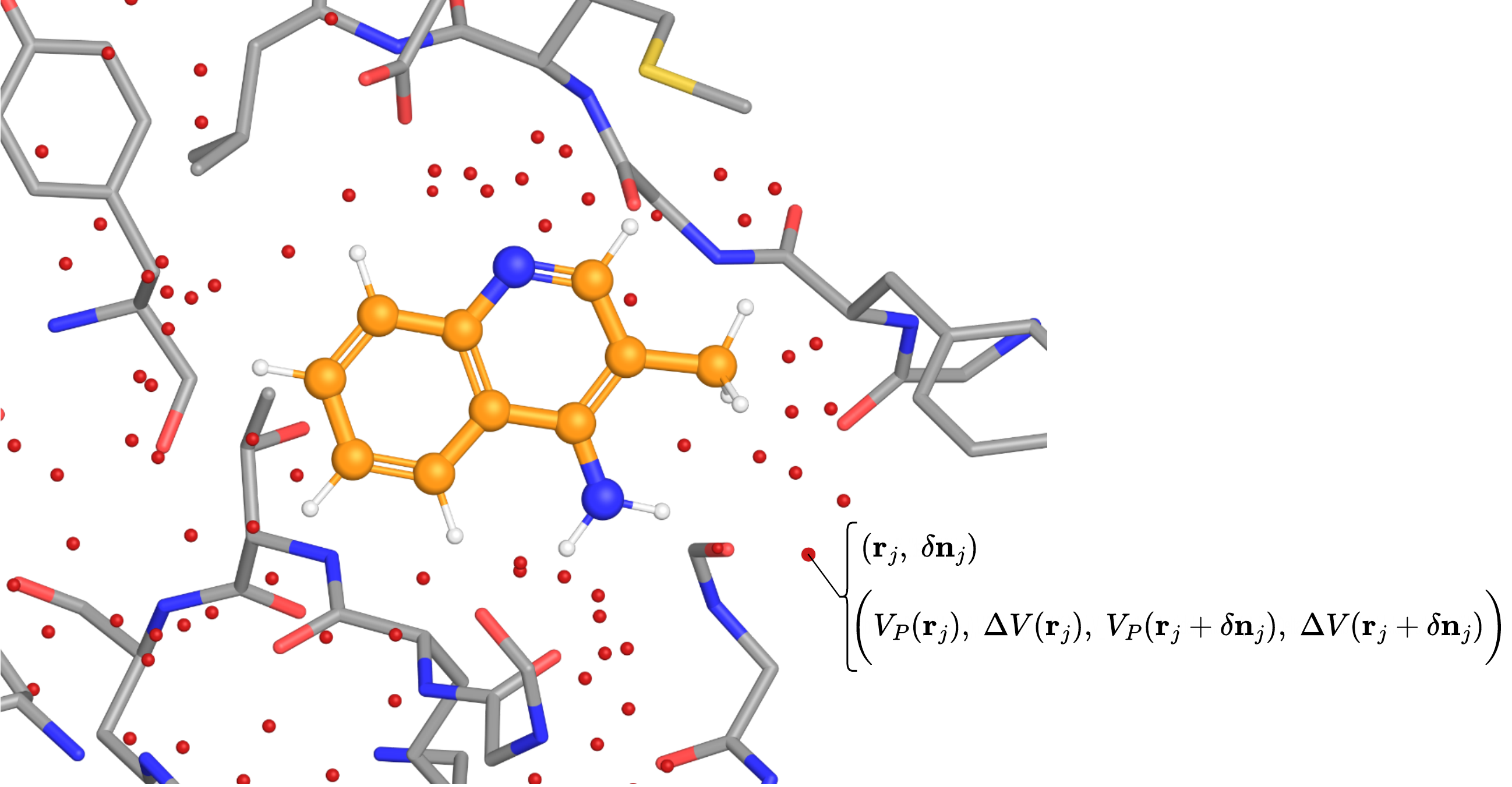}
	\caption{Each pocket ESP node carries equivariant features $(\mathbf{r}_j,\ \delta\,\mathbf{n}_j)$ and invariant features $\big(V_{\mathrm{P}}(\mathbf{r}_j), \Delta V(\mathbf{r}_j), V_{\mathrm{P}}(\mathbf{r}_j + \delta\,\mathbf{n}_j), \Delta V(\mathbf{r}_j + \delta\,\mathbf{n}_j)\big)$. For clarity, only a subset of the points is shown.}
	\label{fig:pocket_esp}
\end{figure}

The electrostatic potential (ESP) was evaluated on two shells of approximately equidistant points on a smoothed molecular surface. The first shell consists of points $\mathbf{r}_i\in \rr^3$, each carrying an outward unit normal $\mathbf{n}_i\in \rr^3$ (see Figure~\ref{fig:ligand_esp} a). The second shell is its offset along these normals, with points $\mathbf{r}_i + \delta\,\mathbf{n}_i\in \rr^3$, for an offset scaling factor $\delta>0$ . The two shells are thus in one-to-one correspondence, and the pair of values obtained at each surface position resolves the variation of the potential along the normal, which a single shell cannot represent. Separate two-shell point sets were constructed for the reference ligand and for the protein pocket (see Figure \ref{fig:pocket_esp}).

For the pocket, the points lie on a smooth envelope enclosing the pocket atoms, obtained as an isosurface of a sum of atom-centred Gaussians and sampled at a minimum spacing of 1.0~\AA{} with a shell separation offset of $\delta = 0.2$~\AA{}. Only points within 8~\AA{} of the reference ligand were retained.

For the reference ligands, a more sparse set of surface points was chosen at a minimum spacing of 2.5~\AA{} with $\delta = 0.5$~\AA{}. This prevents the model being too biased to the reference structure.

\subsection{ESP evaluation at surface points}
\label{sec:esp_def}
We evaluate the electrostatic potential (ESP) at the constructed surface points at the GFN2-xTB level with ALPB implicit water solvation.

At the ligand surface points, we calculated the ESP of the corresponding reference ligand alone, which we denote as $V_{\mathrm{L}}$. Since surface-point construction and ESP evaluation are identical for the small molecules of GEOM-drugs and for the isolated ligands of CrossDocked2020, the conditioning signal transfers directly between pretraining and fine-tuning.

At the pocket surface points, we performed three independent calculations, yielding the ESP of the ligand $V_{\mathrm{L}}(\mathbf{r})$, of the pocket $V_{\mathrm{P}}(\mathbf{r})$, and of the protein--ligand complex $V_{\mathrm{PL}}(\mathbf{r})$. We define the interaction residual
\begin{equation}
	\Delta V(\mathbf{r}) = V_{\mathrm{PL}}(\mathbf{r}) - V_{\mathrm{P}}(\mathbf{r}) - V_{\mathrm{L}}(\mathbf{r}).
	\label{eq:residual}
\end{equation}

The interaction potential $\Delta V$ represents the change in potential due to electronic reorganisation upon binding, including polarisation and charge transfer, as well as changes in the solvent reaction field upon burial of the binding interface.

An arcsinh normalisation is applied before the ESP context information enters the neural network, to prevent numerical issues arising from the wide span of values.

The data preparation pipeline of protonation, GFN2-xTB minimization and ESP evaluation at the surface points is illustrated Figure \ref{fig:overview} a.

\subsection{Model architecture, pretraining, and fine-tuning}

In the following we describe our two models \textit{SQUID-A} (Figure \ref{fig:overview} b) and \textit{SQUID-F} (Figure \ref{fig:overview} c). Both models were trained for the multi-task objective of ligand-based scaffold hopping, structure-based scaffold hopping and de novo design by conditioning on the corresponding electrostatics potentials as additional context information (see Figure \ref{fig:overview} d).

\subsubsection{SQUID-A}
\label{sec:squid-a}

Flowr.Root is a state-of-the-art fully-atomistic multi-task foundation model for de novo design, interaction-conditional generation, scaffold hopping, fragment growing and replacement. It consists of an SE(3)-equivariant pocket encoder and a ligand decoder. The pocket encoder applies equivariant self-attention to output invariant and equivariant features per pocket atom. The ligand decoder alternates equivariant self-attention over the ligand with cross-attention to the pocket nodes. Flowr.Root inherits its scalability from an adaptation of Semla-layers as its backbone and combines continuous and discrete flow matching for the prediction of the atomic coordinates, atom types, bond orders, formal charges and hybridization states. We refer to ~\cite{Cremer_2026} and~\cite{flowr_root} for more details on the architecture and loss function.

Building on the core design of Flowr.Root, we incorporate the ESP surface points into the model as additional context. To reduce the computational load, the second shell is represented relative the first. Thus, we define a pocket ESP node to consist of its coordinate $\mathbf{r}_i \in \rr^3$, the orthogonal offset vector $\delta\,\mathbf{n}_i \in \rr^3$ to the second shell point and the respective ESP values $V_{\mathrm{P}}(\mathbf{r}_i)$, $\Delta V(\mathbf{r}_i)$, $V_{\mathrm{P}}(\mathbf{r}_i + \delta\,\mathbf{n}_i)$, $\Delta V(\mathbf{r}_i + \delta\,\mathbf{n}_i)$, see Figure \ref{fig:pocket_esp}. Similarly, the ligand ESP nodes consist of the equivariant features $(\mathbf{r}_j,\, \delta\,\mathbf{n}_j)$ and the invariant features $\bigl(V_{\mathrm{L}}(\mathbf{r}_j),\, V_{\mathrm{L}}(\mathbf{r}_j + \delta\,\mathbf{n}_j)\bigr)$ (see Figure \ref{fig:ligand_esp} b).

The ESP nodes enter the model as pure context: they are embedded once and are never updated by the network. In every layer of the ligand decoder, the ligand atoms attend to ESP nodes by cross-attention, the former supplying the queries and the latter the keys and values.

The ligand and the pocket surface points are read by two separate branches with their own normalisations and weights, each producing an invariant and an equivariant update that is added residually to the atom representation. For the pocket ESP nodes, attention is restricted to atom--node pairs within 6~\AA{}, while there is no distance-based cutoff for attending to the ligand ESP nodes. The edge lengths are embedded via Gaussian radial basis functions. 

Whenever surface points are absent (as necessarily occurring for jointly training on small molecule and complex data), the corresponding residual update is masked to zero. The pocket-ESP branch is in addition conditioned on the presence of the reference ligand, through a learned shift of the query features before the attention and a scalar sigmoid gate on its output. Note that the interaction residual \eqref{eq:residual} can only be defined given a reference ligand. In de novo generation no such ligand exists, hence the two $\Delta V$ channels carry no value and are set to zero. An additional binary flag dimension allows the model to distinguish a zeroed out $\Delta V$ due to the absence of a reference ligand, from a truly vanishing interaction term. 

Both the ligand decoder and the pocket encoder are 6 layers deep, and all attention uses 16 heads. Each ligand atom carries 384 invariant features and 32 equivariant coordinate sets, each pocket atom 256 invariant features. An ESP node carries 48 invariant features, together with 32 equivariant coordinate sets obtained from $(\mathbf{r}_i,\, \delta\,\mathbf{n}_i)$ by a bias-free linear map. In total the model possesses 16.1~M learnable parameters, of which the ESP conditioning accounts for 0.6~M, split evenly between the ligand and the pocket branch.

Pretraining is performed ligand-based only, while fine-tuning is performed on protein-ligand complexes. All conditioning branches have zero-initialised output projections and therefore contribute exactly zero on their first evaluation. Fine-tuning thus starts from the ligand-based pretrained model itself, and hence from chemically valid structures.

We pretrained on GEOM-drugs for 700 epochs, conditioning on the ligand surface points alone. Training was distributed over four AMD Instinct MI250X accelerators that are exposed as eight logical GPU devices. We used AdamW with learning rate $10^{-3}$, decayed exponentially by $0.998$ per epoch after 2000 warm-up steps, weight decay $10^{-4}$, and gradient clipping at 10.

To improve robustness and generalizability of the model, several dropout mechanisms on the ESP nodes are employed: With probability $0.5$ the ligand ESP surface points are removed entirely, which reduces the learning task to unconditional molecule generation. Furthermore, with probability $0.5$ either a spherical region of the ligand ESP surface points or its complement is dropped. Finally, with probability $0.5$ per-point dropout activates and then removes each remaining ESP node independently with probability $0.5$. The model thus sees complete, partially occluded, sparsely sampled, and absent fields.

For fine-tuning on CrossDocked2020 the pretrained ligand decoder was frozen, leaving 5.8~M parameters trainable in the pocket encoder and the pocket-conditioning branch. We trained for 120 epochs on the same hardware and with the same optimiser settings. In order to jointly train for structure-based scaffold hopping and de novo design, the ligand ESP $V_{L}$ and interaction ESP $\Delta V$ were dropped with probability 0.3.

At inference, the atomic coordinates are drawn from a standard normal distribution and the categorical variables (atom types, bond orders, formal charges and hybridization states) are drawn uniformly from their respective vocabularies. The number of atom slots is determined by the size the reference ligand plus 10\% headroom. The model may mask atom slots by assigning virtual element types, allowing size flexibility during generation.

The atom coordinates are generated by applying 100 Euler steps on the learned vector field. At every time step, also the categorical variables are resampled according to the discrete flow matching transition probabilities. The prediction of the preceding step is fed back to the network as self-conditioning input. In the final time step the categorical variables are assigned as argmax over the predicted probabilities instead of sampling.

\subsubsection{SQUID-F}

AnewOmni is an SE(3)-equivariant generative model for biomolecular complexes
that represents a structure as a set of \emph{fragments}, each carrying its own
local all-heavy-atom geometry. It consists of two major components: Firstly, a variational autoencoder (VAE) that encodes-decodes between an all-heavy-atom representation and a continuous fragment-wise latent representation where each fragment carries an invariant token and a position coordinate (Figure \ref{fig:overview}~c.A). Secondly, a latent diffusion model that generates these
latent tokens and coordinates from Gaussian noise (Figure \ref{fig:overview}~c.C). Generation proceeds
in two stages: The diffusion model produces the latent representation of the fragment types and places their approximate centres; the VAE decoder then reconstructs the fragment types (Figure \ref{fig:overview} Decoder-I), all heavy atom's coordinates, and several discrete variables (Figure \ref{fig:overview}~c.B).

SQUID-F builds on the core design of AnewOmni, however includes ESP surface points as additional context for joint multi-task training of ligand-based and structure-based scaffold hopping,  and de novo design (see Figure \ref{fig:overview} d). Furthermore, SQUID-F predicts implicit protonation states via formal-charges. In the following, we first explain conceptually the VAE encoder, VAE decoder and the latent diffusion. Afterwards we discuss more architectural details of each component and how the ESP surface points enter the networks as additional context.

The VAE encoder relies as an initial component on a fixed fragment vocabulary to partition a biomolecule into fragments. The fragment vocabulary is constructed once from ChEMBL using a graph-based analogue of byte-pair encoding. Molecules are read as SMILES and kekulised,
representing aromatic rings through alternating single and double bonds.
Starting from single atoms, the algorithm iteratively merges the most frequent
pair of adjacent fragments across the corpus over 290 iterations, applying each
merge to all molecules. Ring-internal merges take precedence over
ring--substituent merges, so ring fragments form before their substituents are
incorporated. The resulting vocabulary contains 290 fragments spanning 2--32
heavy atoms, with a median of 5. Together with the chemical elements, standard
amino acids and nucleobases, the model uses 437 fragment token types.

The vocabulary is fixed after construction and used to tokenise GEOM-Drugs and
CrossDocked2020. Standard amino acids are fragmented at the residue level, while
non-standard residues and ligands are tokenised into molecular fragments.
Unmatched atoms are retained as single-atom tokens to ensure complete coverage.
This yields a median of 6 fragments per molecule for GEOM-Drugs, and 58
fragments per pocket and 6 per ligand for CrossDocked2020.

For the remaining discussion we denote by $\mathcal{G}$ a given molecular graph (heavy atoms only) consisting of the atom nodes $a \in \mathcal{A}$ that are grouped into fragments $b\in \mathcal{B}$, with $\mathcal{A}_b \subset \mathcal{A}$ being the set of atoms in fragment $b$. We denote by $\mathcal{G}_\mathcal{B}$ the corresponding fragment graph consisting of fragments as nodes.

An equivariant point-transformer operates on the all-heavy-atom graph $\mathcal{G}$, yielding invariant and equivariant features per atom node. After mean-pooling over the atom nodes of each fragment in the graph, the network outputs an equivariant feature $\boldsymbol{\mu}^{\mathbf{x}}_b\in \rr^3$ and invariant features $\sigma_{b}^{\mathbf{x}},\sigma_{b}^{\mathbf{h}},\boldsymbol{\mu}_{b}^{\mathbf{h}}\in \rr\times \rr \times \rr^8$ per fragment $b\in \mathcal{B}$.

The tuples $(\boldsymbol{\mu}^{\mathbf{x}}_b, \sigma_{b}^{\mathbf{x}})\in \rr^{3}\times \rr$, and $(\boldsymbol{\mu}_{b}^{\mathbf{h}}, \sigma_{b}^{\mathbf{h}})\in \rr^{8}\times \rr$ serve as parametrizations of two Gaussian distributions to draw an equivariant coordinate $\mathbf{x}_b \in \mathbb{R}^{3}$ and invariant latent token $\mathbf{h}_b \in \mathbb{R}^{8}$ per fragment

\begin{equation}
	\begin{split}
		\mathbf{x}_{b}    &\sim \mathcal{N}\!\bigl(\boldsymbol{\mu}^{\mathbf{x}}_b,\;
		(\sigma_b^{\mathbf{x}})^{2}\,\mathbf{I}_3\bigr), \\[2pt]
		\mathbf{h}_b   &\sim \mathcal{N}\!\bigl(\boldsymbol{\mu}^{\mathbf{h}}_b,\;
		(\sigma_b^{\mathbf{h}})^{2}\,\mathbf{I}_8\bigr).
	\end{split}
	\label{eq:frag-encoder-gaussian}
\end{equation}

The Decoder-I network (see Figure \ref{fig:overview}~c.A) operates on the fragment graph $\mathcal{G}_\mathcal{B}$, each fragment node $b \in \mathcal{B}$ carrying the features $(\mathbf{x}_{b},\mathbf{h}_b)$.  Decoder-I aims to reconstruct the fragment type per node, which is supervised via a cross entropy loss term $\mathcal{L}_{\text{CE}}^{\text{type}}$ (see the total VAE-loss function \eqref{eq:vae_loss}). Note that the element types of atoms within a fragment and intra-fragment bonds are implied by the fragment types and will not need prediction.  

The second decoder component Decoder-II (see Figure \ref{fig:overview}~c.B) is trained to restore the coordinates of the heavy atoms, the formal charges, and the inter-fragment bonds. Note that at training stage, the Decoder-II does not rely on the fragment type prediction of Decoder-I, but instead is given the true fragment types of the sample structure.

More specifically, the atomic coordinates of each fragment are reconstructed using independent conditional flow matching. The atom's initial coordinates are distributed independently, normally around the corresponding fragments coordinate $\mathbf{x}_{b}\in \rr^3$ defined in \eqref{eq:frag-encoder-gaussian}:

\begin{equation}
	\mathbf{x}_{a}^{0} \sim \mathcal{N}(\mathbf{x}_{b}, \mathbf{I}_{3}), \quad \text{for all } a \in \mathcal{A}_{b}, b \in \mathcal{B}.
\end{equation}

Denoting the atom's $a\in \mathcal{A}$ true reference position by $\mathbf{x}_{a}^{1}\in \rr^{3}$, the conditional interpolation  path is defined as
\begin{equation}
	\mathbf{x}_a(t) := (1-t)\,\mathbf{x}^{0}_a + t\,\mathbf{x}^{1}_a ,
	\qquad t \in [0,1] ,
	\label{eq:frag-flow-path}
\end{equation}
and the constant conditional vector field as 
\begin{equation}
	\mathbf{u}^{a}\bigl(\mathbf{x} \mid
	\mathbf{x}^{0}_a,\,\mathbf{x}^{1}_a\bigr)
	:= \mathbf{x}^{1}_a - \mathbf{x}^{0}_a .
	\label{eq:frag-flow-field}
\end{equation}
Sampling a time point $t\in [0,1]$ uniformly, the Decoder-II network takes as input the time point t, as well as the interpolated molecular graph graph $\mathcal{G}(t)$, whose nodes carry the intermediate coordinates $\mathbf{x}_a(t)$ (defined as in \eqref{eq:frag-flow-path}) to output the vector $\mathbf{v}_{\theta}^{a}\bigl(\mathcal{G}(t),\,t\bigr)$ per atom node $a\in \mathcal{A}$ as a prediction of \eqref{eq:frag-flow-field}. The conditional flow-matching loss is the mean squared deviation between the predicted and the conditional vector field
\begin{equation}
	\begin{split}
		\mathcal{L}_{\mathrm{FM}}^{t}
		&:=
		\frac{1}{\lvert\mathcal{A}\rvert}
		\sum_{a \in \mathcal{A}} \\[2pt]
		&\quad
		\bigl\lVert \mathbf{v}_{\theta}^{a}\bigl(\mathcal{G}(t),\,t\bigr) - \mathbf{u}^{a}\bigl(\mathbf{x}_a(t) \mid \mathbf{x}^{0}_a,\,\mathbf{x}^{1}_a\bigr) \bigr\rVert_{2}^{2} \\[4pt]
		&=
		\frac{1}{\lvert\mathcal{A}\rvert}
		\sum_{a \in \mathcal{A}} \\[2pt]
		&\quad
		\bigl\lVert \mathbf{v}_{\theta}^{a}\bigl(\mathcal{G}(t),\,t\bigr) - \bigl(\mathbf{x}^{1}_a - \mathbf{x}^{0}_a\bigr) \bigr\rVert_{2}^{2} .
	\end{split}
	\label{eq:frag-fm-loss}
\end{equation}

Furthermore, an additional penalization on the atomic distance deviation from the reference structure is applied as follows. Let $\mathbf{D}$ be the distance matrix of the atom coordinates of the reference structure and $\mathbf{\hat{D}}^{t}$ the distance matrix of the atom coordinates 

\begin{equation}
	\mathbf{x}_a (t) + (1-t) \cdot \mathbf{v}_{\theta}^{a}\bigl(\mathcal{G}(t),\,t\bigr),
	\label{eq:one_step_euler}
\end{equation}
corresponding to the prediction of the reference structure via one Euler step from the interpolated atomic coordinates. We define the local geometry distance loss term 

\begin{equation}
	\mathcal{L}_{\text{dist}}^{t}:= \sum_{a,a' \in \mathcal{A},D_{aa'} \leq 6 } \mathcal{H}\bigl(\mathbf{\hat{D}}^{t}_{aa'} - \mathbf{D}_{aa'}\bigr), 
	\label{eq:dist_loss}
\end{equation}
where $\mathcal{H}$ denotes the Huber loss (smooth $L_1$). Note that the loss term \eqref{eq:dist_loss} is only applied for $t > 0.75$, where the predictions by only one Euler step \eqref{eq:one_step_euler} are meaningful enough (see total loss function \eqref{eq:vae_loss}). 

Besides predicting the vector $\mathbf{v}_\theta$, the Decoder-II also predicts the inter-fragment bond types and atom-wise formal charges of the reference structure given the interpolated molecular graph $\mathcal{G}(t)$. The cross entropy loss terms $\mathcal{L}_{\mathrm{CE}}^{\mathrm{bond},\,t},\mathcal{L}_{\mathrm{CE}}^{\mathrm{charge},\,t}$ with respect to the reference structure supervise the bond-order and formal-charge predictions, respectively.

In total, the loss per sample for training the VAE is given by
\begin{equation}
	\begin{split}
		\mathcal{L}_{\mathrm{AE}}^{t}
		&= \lambda_{\mathrm{c}}\,\mathcal{L}_{\mathrm{FM}}^{t} \\[2pt]
		&\quad + \lambda_{\mathrm{d}}\,
		\mathbf{1}_{\{t > 0.75\}}\,
		\mathcal{L}_{\text{dist}}^{t} \\[2pt]
		&\quad + \lambda_{\mathrm{bond}}\,\mathcal{L}_{\mathrm{CE}}^{\mathrm{bond},\,t}
		+ \lambda_{\mathrm{charge}}\,\mathcal{L}_{\mathrm{CE}}^{\mathrm{charge},\,t} \\[2pt]
		&\quad + \lambda_{\mathrm{type}}\,\mathcal{L}_{\mathrm{CE}}^{\mathrm{type}} \\[2pt]
		&\quad + \frac{1}{\lvert\mathcal{B}\rvert}\sum_{b \in \mathcal{B}}
		\bigl( \lambda_{\mathbf{x}}\,\mathcal{L}^{\mathbf{x},b}_{KL}
		+ \lambda_{\mathbf{h}}\,\mathcal{L}^{\mathbf{h},b}_{KL} \bigr) ,
	\end{split}
	\label{eq:vae_loss}
\end{equation}
where
$t \sim \mathcal{U}[0,1]$ and
\begin{equation*}
	\begin{split}
		\mathcal{L}^{\mathbf{x},b}_{KL} &= D_{\mathrm{KL}}\bigl[\,
		\mathcal{N}\!\bigl(\boldsymbol{\mu}^{\mathbf{x}}_b,\;(\sigma_b^{\mathbf{x}})^{2}\,\mathbf{I}_3\bigr)
		\;\Vert\; \mathcal{N}(\bar{\mathbf{x}}_b,\, \mathbf{I}_3)\,\bigr] , \\[2pt]
		\mathcal{L}^{\mathbf{h},b}_{KL} &= D_{\mathrm{KL}}\bigl[\,
		\mathcal{N}\!\bigl(\boldsymbol{\mu}^{\mathbf{h}}_b,\;
		(\sigma_b^{\mathbf{h}})^{2}\,\mathbf{I}_8\bigr)
		\;\Vert\; \mathcal{N}(\mathbf{0},\, \mathbf{I}_8)\,\bigr] ,
	\end{split}
\end{equation*}
are the regularization loss terms of the encoder predictions (see equation \eqref{eq:frag-encoder-gaussian}) with reference structure fragment centers $\bar{\mathbf{x}}_b\in \rr^3$. Note that, although the sum of the remaining loss terms can be interpreted as reconstruction loss, it does not represent a likelihood of reconstruction. As such, equation \eqref{eq:vae_loss} should be viewed as an ELBO-inspired loss function rather than an exact ELBO loss that was historically used for training VAEs. The weight coefficients are given by $\lambda_{\mathrm{c}} = \lambda_{\mathrm{type}} = 1.0$, $\lambda_{\mathrm{bond}} = \lambda_{\mathrm{charge}} = \lambda_{\mathrm{d}} = 0.5$, $\lambda_{\mathbf{x}} = 1.0$ and $\lambda_{\mathbf{h}} = 0.8$.

After training the VAE its weights are frozen. Note that inference by the VAE alone would not be possible, since the regularization loss $\mathcal{L}^{\mathbf{x},b}_{KL}$ pulls the latent distribution towards data-dependant fragment centers $\bar{\mathbf{x}}_b$. For that purpose, a latent diffusion model is trained to map the normal distribution to the empirical latent distribution of VAE encoder outputs $(\boldsymbol{\mu}^{\mathbf{x}}_b, \boldsymbol{\mu}^{\mathbf{h}}_b)_{b\in \mathcal{B}}$. While the purpose of the VAE is to construct a compact and well structured latent representation as well as the translation maps to and from the all-heavy atom representation, the latent diffusion enables an expressive mapping from the normal distribution to the latent representation.

The latent diffusion model uses a cosine variance schedule with $T = 100$ steps
and offset $s = 0.01$: For $\tau \in \{0,...,T\}$ define
\begin{equation}
	\bar{\alpha}_\tau := \frac{f(\tau)}{f(0)},\quad
	f(\tau) := \cos^{2}\!\Bigl( \frac{\pi}{2}\,
	\frac{\tau/T + s}{1 + s} \Bigr) .
	\label{eq:frag-ldm-schedule}
\end{equation}
For a given VAE encoder output sample pair $(\boldsymbol{\mu}^{\mathbf{x}}_b, \boldsymbol{\mu}^{\mathbf{h}}_b)$ we define the interpolation steps towards Gaussian noise
\begin{equation}
	\begin{split}
		\boldsymbol{\mu}_{b,\tau}^{\mathbf{x}}(\boldsymbol{\epsilon}_{b,\tau}^{\mathbf{x}}) &:= \sqrt{\bar{\alpha}_\tau}\,\boldsymbol{\mu}^{\mathbf{x}}_b + \sqrt{1-\bar{\alpha}_\tau}\,
		\boldsymbol{\epsilon}_{b,\tau}^{\mathbf{x}} , \\[2pt]
		\boldsymbol{\mu}_{b,\tau}^{\mathbf{h}}(\boldsymbol{\epsilon}_{b,\tau}^{\mathbf{h}}) &:= \sqrt{\bar{\alpha}_\tau}\,\boldsymbol{\mu}^{\mathbf{h}}_b + \sqrt{1-\bar{\alpha}_\tau}\,
		\boldsymbol{\epsilon}_{b,\tau}^{\mathbf{h}} , \\[2pt]
	\end{split}
	\label{eq:frag-ldm-noise}
\end{equation}
where
$\boldsymbol{\epsilon}_{b,\tau}^{\mathbf{x}}\sim \mathcal{N}(\mathbf{0},\, \mathbf{I}_3),\boldsymbol{\epsilon}_{b,\tau}^{\mathbf{h}}\sim \mathcal{N}(\mathbf{0},\, \mathbf{I}_8)$  are sampled independently for $b \in \mathcal{B}$ and $\tau \in \{0,...,T \}$. 

We denote by $\mathcal{G}_{\mathcal{B}}(\tau,\boldsymbol{\epsilon})$ the noise interpolated fragment graph at diffusion step $\tau$, whose nodes $b \in \mathcal{B}$ carry the per-fragment noised latents $\boldsymbol{\mu}_{b,\tau}^{\mathbf{x}}(\boldsymbol{\epsilon}_{b,\tau}^{\mathbf{x}})$ and $\boldsymbol{\mu}_{b,\tau}^{\mathbf{h}}(\boldsymbol{\epsilon}_{b,\tau}^{\mathbf{h}})$ of Eq.~\eqref{eq:frag-ldm-noise}, and $\boldsymbol{\epsilon} \sim \mathcal{N}(\mathbf{0}, \mathbf{I}_{|\mathcal{B}|\cdot (8+3)})$ collects all per-fragment noise vectors. The latent diffusion model $\boldsymbol{\epsilon}_{\psi}$ is trained by the standard $\epsilon$-prediction mean-squared error,
\begin{equation*}
	\begin{split}
		\mathcal{L}_{\mathrm{LDM}}
		&= \mathbb{E}_{\tau \sim \mathcal{U}\{0,\dots,T\}}
		[||\boldsymbol{\epsilon}_{\psi}(\mathcal{G}_{\mathcal{B}}(\tau,\boldsymbol{\epsilon}),\,\tau)-\boldsymbol{\epsilon}||_{2}^{2}].
	\end{split}
\end{equation*}

In the following we provide more details on the network architectures, the  incorporation of ESP context information and training and inference details.

VAE encoder, decoder and the latent diffusion all are based on an equivariant point attention network as the architectural backbone, consisting of 6 layers with 8 attention heads and 512 invariant node feature dimensions. Each layer alternates node-distance biased equivariant attention, and a gated-vector feed-forward block. 

We incorporate the ESP surface points as additional
context, with ESP nodes defined exactly as in Section \ref{sec:esp_def}. ESP conditioning is applied in the decoder and in the latent diffusion model, but not in the encoder. The field thus acts only on the generative components that are active at inference time. In every layer of both components, the ligand nodes (atoms in the decoder and fragments in the latent diffusion model) attend to the ESP nodes through cross-attention. The
ligand nodes provide the queries, while the ESP nodes provide the keys
and values. The ligand and the pocket ESP nodes are read by two independent
branches, each a stack of cross-attention layers with its own embedding,
projection and gating weights. Each branch returns an invariant and an equivariant update that is added residually to the ligand nodes. In the decoder, each
atom attends to its $k$ nearest ESP nodes; we use $k=180$ for the pocket ESP nodes and $k=256$ for the ligand ESP nodes. In the diffusion model each ligand fragment attends to all ESP
nodes.

Similar to SQUID-A (see Section~\ref{sec:squid-a}), in the case of de novo design, the ligand dependant channels are masked to zero, with a binary flag as additional pocket node feature indicating the absence of a reference ligand. As in SQUID-A, the pocket-dependant residual update channel has a scalar gate initialised to zero. During ligand-based pretraining, no pocket field is provided, so the corresponding branch is never evaluated and its gate remains at zero until fine-tuning updates it.

SQUID-F possesses in total 195.7~M learnable parameters, distributed as 34.7~M in the VAE encoder, 60.1~M in the VAE decoder and 96.1~M parameters. 

Pretraining uses ligand-only data, fine-tuning protein--ligand complexes. In
each phase the autoencoder is trained first and then frozen. Fine-tuning starts from the pretrained checkpoints of VAE and latent diffusion model. All runs use AdamW with learning rate $10^{-4}$ and gradient clipping at 10. The learning rate is multiplied by $0.8$
after five validations without improvement, with a floor of $5 \times 10^{-6}$;
training stops after 8 such validations for the autoencoder and 10 for the
diffusion model, corresponding to 16 and 100 epochs at validation intervals of 2
and 10. The maximum is 300 epochs. Batches follow a fixed quadratic token
budget, capped at 128 molecules in pretraining and 256 in fine-tuning.

We pretrained on GEOM-Drugs using 4 A100 (80~GB) GPUs, conditioning on the
ligand surface points alone. We applied similar dropout mechanisms on the ESP surface points as in section ~\ref{sec:esp_def}. Fine-tuning on CrossDocked2020 was performed on 4 H200 GPUs. The pocket surface points and the interaction residual enter at this stage. Similarly as described in Section ~\ref{sec:squid-a}, fine-tuning was performed jointly for structure-based scaffold hopping and de novo design by randomly dropping the ligand ESP $V_{L}$ and interaction ESP $\Delta V$.

At inference time, Gaussian samples are first propagated by 100 SDE sampling steps of the latent diffusion to obtain a latent 8 dimensional invariant token vector $\hat{\boldsymbol{\mu}}^{\mathbf{h}}_b$ and a 3 dimensional equivariant coordinate $\hat{\boldsymbol{\mu}}^{\mathbf{x}}_b$ per fragment. The Decoder-I then decodes the fragment type. The atom types and intra-fragment bonds are determined by the predicted fragment type and the Decoder-II generates the atom coordinates via 10 ODE Euler steps along the predicted vector field, with initial samples drawn from the Gaussians $\mathcal{N}(\hat{\boldsymbol{\mu}}^{\mathbf{x}}_b,\,\mathbf{I}_3)$. Finally, after the coordinates are predicted, the inter-fragment bond types and formal charges are predicted as argmax of predicted probabilities.

\section{Data availability}
The GEOM-drugs~\cite{geom} and CrossDocked2020~\cite{crossdocked} datasets are
publicly available from their original sources. The data derived from them in
this work---the filtered, protonated and GFN2-xTB-minimised protein--ligand
complexes used for fine-tuning, the surface point clouds and their ESP
annotations---and the molecules generated at the 81 test binding sites are not
released with this preprint, as they underpin work in progress. They are
available from the corresponding author on reasonable request, and will be
deposited in a public repository on publication of the peer-reviewed
article.

\section{Code availability}
The training, inference and evaluation code for SQUID-A and SQUID-F, the
trained model weights and the ESP annotation pipeline are likewise not
released with this preprint, and are available from the corresponding author
on reasonable request; they will be made public on publication of the
peer-reviewed article. The two models build on the publicly available
Flowr.Root~\cite{flowr_root} and AnewOmni~\cite{anewOmni} codebases. The data
preparation pipeline additionally depends on the commercial Schr\"odinger
Protein Preparation Wizard and Epik for protonation-state assignment.

\section{Acknowledgements}
We thank Ziran Wei for assisting the data generation.

\section{Author contributions}
F.B.H. and G.M.J.B. conceived the study. F.B.H. prepared the data and the ESP annotation pipeline. F.B.H. developed SQUID-A. Z.S. developed SQUID-F and executed the evaluations of both models. F.B.H. and Z.S. designed the experiments and analysed the data. G.M.J.B. supervised the work and acquired funding. All authors wrote the manuscript.

\section{Competing interests}
The authors declare no competing interests.

%%%%%%%%%%%%%%%%%%%%%%%%%%%%%%%%%%%%%%%%%%%%%%%%%%%%%%%%%%%%%%%%%%%%%
\clearpage
\bibliography{squid}

%%%%%%%%%%%%%%%%%%%%%%%%%%%%%%%%%%%%%%%%%%%%%%%%%%%%%%%%%%%%%%%%%%%%%
%% Supplementary Information
%% For submission this section is split off into a separate PDF; it is
%% kept here so that the single build stays self-contained.
%%%%%%%%%%%%%%%%%%%%%%%%%%%%%%%%%%%%%%%%%%%%%%%%%%%%%%%%%%%%%%%%%%%%%
\clearpage
\setcounter{figure}{0}
\renewcommand{\thefigure}{S\arabic{figure}}
\singlespacing
\nolinenumbers

\section{Supplementary Information}

\subsection{Supplementary Note 1: threshold robustness}
\label{sec:threshgrid}

\begin{figure}[h]
    \centering
    \includegraphics[width=\columnwidth]{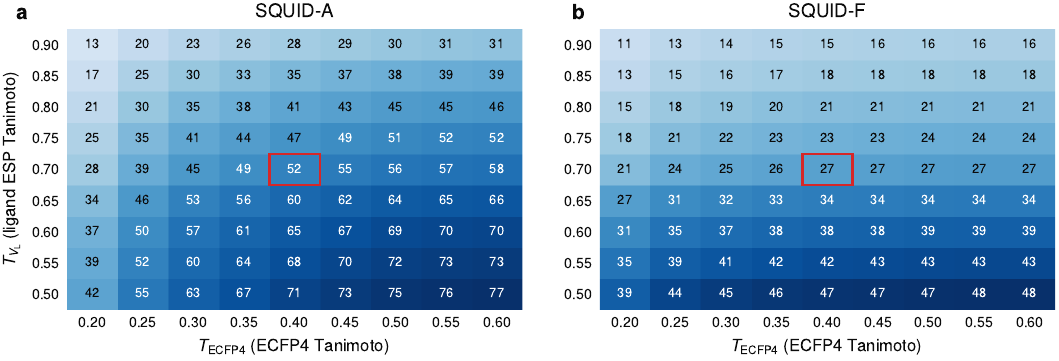}
    \caption{\textbf{Joint hit rate as a function of the electrostatic and
        chemical similarity thresholds for the ligand ESP.}
        Each cell represents a pair of thresholds $(\kappa, \tau)$, where
        $\kappa$ is the column threshold for chemical similarity and $\tau$
        is the row threshold for ligand ESP similarity. The cell reports
        $P(T_{V_{\mathrm{L}}} \geq \tau \,\cap\,
        T_{\mathrm{ECFP4}} \leq \kappa)$, corresponding to the percentage
        of uPB-valid generations satisfying both criteria, for
        \textbf{a}, SQUID-A and \textbf{b}, SQUID-F. The chemical similarity
        threshold $\kappa$ ranges from $0.20$ to $0.60$, and the
        electrostatic threshold $\tau$ from $0.50$ to $0.90$, both
        in steps of $0.05$. The red square marks the operating point
        $(\kappa, \tau) = (0.40, 0.70)$ used in the main text.}
    \label{fig:threshgrid_vl}
\end{figure}

The hit criteria used throughout the main text combine an electrostatic
similarity threshold of $0.70$ with an ECFP4 similarity threshold of $0.40$.
Supplementary Fig.~\ref{fig:threshgrid_vl} reports the joint hit rate for
the ligand ESP $V_{\mathrm{L}}$ under structure-based conditioning across
a grid of both thresholds, demonstrating that the conclusions do not depend
on this particular choice. As expected, the hit rate varies monotonically
with both thresholds.
At the operating point, the joint hit rates are $52.4\%$ and $26.6\%$ for
SQUID-A and SQUID-F, respectively, corresponding to the
$P(A \cap B)$ column of Table~\ref{tab:decoupling}. The odds ratio between
satisfying the electrostatic recovery and chemical dissimilarity criteria
remains below $1$ at every point in the grid. It ranges from $0.10$ to
$0.37$ for SQUID-A and from $0.06$ to $0.37$ for SQUID-F.

\begin{figure}[h]
    \centering
    \includegraphics[width=\columnwidth]{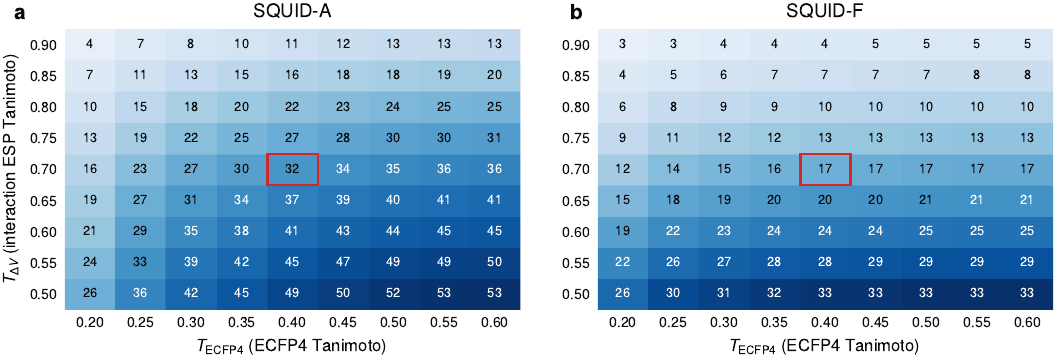}
    \caption{\textbf{Joint hit rate as a function of the electrostatic and
        chemical similarity thresholds for the interaction ESP.}
        As in Supplementary Fig.~\ref{fig:threshgrid_vl}, with each cell
        reporting
        $P(T_{\Delta V} \geq \tau \,\cap\,
        T_{\mathrm{ECFP4}} \leq \kappa)$, using the interaction ESP
        $\Delta V$ evaluated at the pocket surface points and the same
        uPB-valid structure-based generations.}
    \label{fig:threshgrid_dv}
\end{figure}

The same analysis for the interaction ESP $\Delta V$, computed over the
same uPB-valid generations (Supplementary Fig.~\ref{fig:threshgrid_dv}), gives a
consistent result. At the operating point, the joint hit rates are
$32.2\%$ and $16.6\%$ for SQUID-A and SQUID-F, respectively. The odds
ratio ranges from $0.09$ to $0.37$ for SQUID-A and from $0.04$ to
$0.29$ for SQUID-F.

\subsection{Supplementary Note 2: scaffold-hopping examples}
\label{sec:hopping-examples}

\refstepcounter{figure}\label{fig:hopping-examples}%

The following pages show nine binding sites for which \emph{both} SQUID-A
and SQUID-F produce PoseBusters-valid binders with
$T_{V_{\mathrm{L}}} \geq 0.70$ and $T_{\Delta V} \geq 0.70$, and which
are chemically different from the reference ligand, having a different
Bemis--Murcko scaffold and $T_{\mathrm{ECFP4}} \leq 0.40$. In addition,
the generated molecules satisfy a set of chemical-plausibility filters:
they have the same net formal charge as the reference ligand, and their
heavy-atom counts are within $\pm 30\%$ of the reference ligand's.

Each example occupies one row of three columns: the reference ligand,
the SQUID-A generation and the SQUID-F generation, all shown in the same
binding site and from the same viewpoint. The upper image shows the
bound pose in the pocket (reference ligand carbons in orange, generated
ligand carbons in aquamarine, nearby pocket residues as grey sticks, and
more distant residues as thin lines), followed by the structural formula
and the numerical values underneath. The $V_{\mathrm{L}}$ Tanimoto
coefficient compares the generated molecule's electrostatic potential
with that of the reference ligand, evaluated at the reference ligand's
surface points. The $\Delta V$ Tanimoto coefficient compares the
interaction residual defined in Eq.~\eqref{eq:residual}, evaluated at
the pocket surface points. The ECFP4 Tanimoto coefficient measures
2D chemical similarity to the reference ligand.

\setlength{\unitlength}{1pt}
\newcounter{hopfig}
\newcommand{\hopcapbody}{%
  \stepcounter{hopfig}%
  \small
  \ifnum\value{hopfig}=1
    \textbf{Supplementary Fig.~\thefigure~\textbar{}} Structure-based scaffold-hopping examples, each row showing a different binding site with the reference ligand (left), SQUID-A's generation
    (centre) and SQUID-F's (right). Structural formula, number of heavy atoms, total charge, electrostatic and chemical similarity metrics to reference ligand underneath.%
  \else
    Supplementary Fig.~\thefigure, continued.%
  \fi}
\includepdf[pages=-,
            pagecommand={\thispagestyle{plain}},
            picturecommand={\put(36,40){\parbox[b]{540pt}{\hopcapbody}}}
           ]{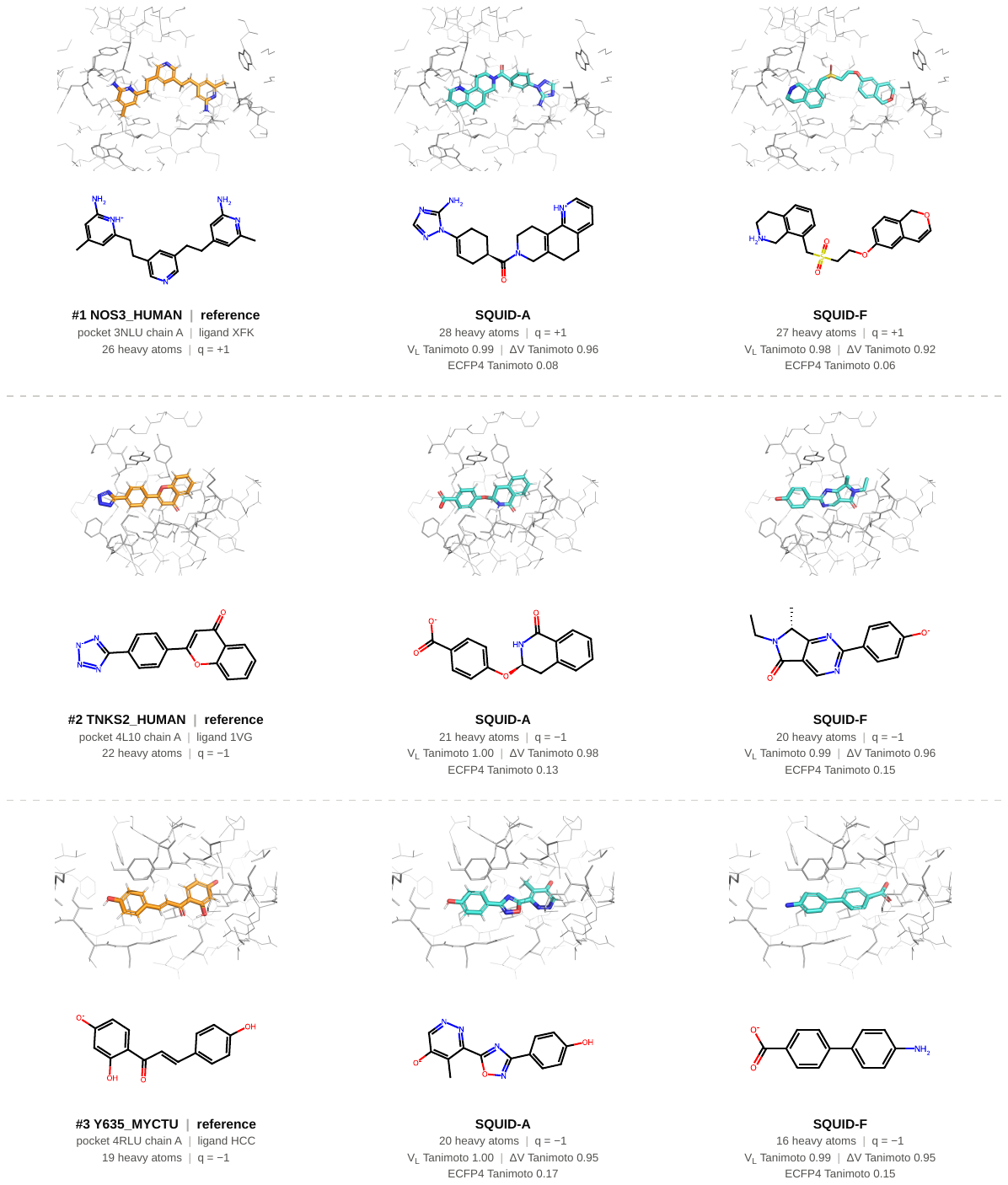}

\end{document}